\documentclass[11pt]{article}

\usepackage{fullpage}
\usepackage{smile}
\usepackage[protrusion=true,expansion=true]{microtype}
\usepackage{colortbl}
\usepackage{xcolor}
\usepackage{tikz}
\usetikzlibrary{arrows.meta,positioning}
\definecolor{LightCyan}{rgb}{0.8, 0.9, 1}
\definecolor{EnvRed}{rgb}{0.78, 0.14, 0.16}
\definecolor{JumpBlue}{rgb}{0.10, 0.35, 0.72}

\allowdisplaybreaks[4]

\newcommand{\DD}{\mathbb{D}}
\newcommand{\Regret}{\mathrm{Regret}}
\newcommand{\val}{\mathrm{val}}
\newcommand{\algname}{\texttt{UE-CCE-LSVI}}
\newcommand{\findcce}{\texttt{FIND\_CCE}}

\newcommand{\algcomment}[1]{\item[]\textcolor{JumpBlue}{\texttt{//}~\textit{#1}}}

\title{\huge Nearly Minimax Optimal Reinforcement Learning for\\Two-Player Zero-Sum Linear Markov Games}

\author
{
    Xuheng Li\thanks{Equal contribution}~\thanks{Department of Computer Science, University of California, Los Angeles, CA 90095, USA; e-mail: {\tt xuheng.li@cs.ucla.edu}}
    ~~
    Qiwei Di\footnotemark[1]~\thanks{Department of Computer Science, University of California, Los Angeles, CA 90095, USA; e-mail: {\tt qiwei2000@cs.ucla.edu}}
    ~~
    Qingyue Zhao\thanks{Department of Computer Science, University of California, Los Angeles, CA 90095, USA; e-mail: {\tt zhaoqy24@cs.ucla.edu}}
    ~~
    Quanquan Gu\thanks{Department of Computer Science, University of California, Los Angeles, CA 90095, USA; e-mail: {\tt qgu@cs.ucla.edu}}
}
\date{}

\begin{document}

\maketitle

\begin{abstract}
We study online reinforcement learning in episodic two-player zero-sum Markov games with linear function approximation, where the transition kernel and the reward function are linear in a known $d$-dimensional feature map. For $K$ episodes of horizon $H$, the best known computationally efficient algorithm has $\tilde{O}(d^{3/2}H^2\sqrt{K})$ regret, which is a factor of $\sqrt{dH}$ larger than the lower bound $\Omega(d\sqrt{H^3K})$. In single-agent linear Markov decision processes, this gap has been closed by variance-weighted regression \citep{he2023nearly,agarwal2023vo}, which requires variance weights fixed in each episode to upper-bound the conditional variances of future value-estimation residuals and is commonly realized through monotone value estimates. In Markov games, however, we show that standard equilibrium backups cannot be monotone: tightening the confidence bounds can shift the equilibrium to poorly explored actions and widen the gap between optimistic and pessimistic values, preventing the usual monotonicity argument from certifying earlier variance weights. To overcome this barrier, we propose \algname{}, which computes an \emph{uncertainty envelope} that upper-bounds the value gap in all future episodes. The envelope augments the variance weights so that they continue to bound residual variances across future equilibrium shifts, and is tested at the initial state to trigger full-episode exploration whenever future uncertainty is large. We prove that \algname{} achieves $\tilde{O}(d\sqrt{H^3K} + d^6H^5)$ regret, which is minimax optimal up to logarithmic factors when $K$ is sufficiently large.
\end{abstract}

\section{Introduction}\label{sec:intro}

Two-player zero-sum Markov games \citep{shapley1953stochastic,littman1994markov} are a standard model for competitive sequential decision making. Two-player competitive games include landmark applications of artificial intelligence such as Go \citep{silver2016mastering}, poker \citep{brown2018superhuman}, and StarCraft~II \citep{vinyals2019grandmaster}. More recently, two-player zero-sum games have also been used to align large language models with human preferences \citep{munos2024nash}. We consider the online self-play setting \citep{bai2020provable,xie2020learning}, where a learner controls both players and interacts with an unknown environment for $K$ episodes of horizon $H$. The performance of the learner is measured by the duality-gap regret, which sums over all episodes the gap between the two players' best-response values against the executed policies. The regret is small only if the executed policies are close to a Nash equilibrium in most episodes.

When the state space is large, sample-efficient learning requires function approximation. Two linear models have been studied for Markov games. In \emph{Linear Mixture Markov Games} \citep{chen2022almost}, the transition kernel is an unknown combination of $d$ known basis kernels, and \citet{chen2022almost} established nearly minimax optimal regret. In \emph{Linear Markov Games} \citep{xie2020learning}, which generalize Linear MDPs \citep{yang2019sample,jin2020provably}, the transition kernel is linear in a known $d$-dimensional feature map of the state and the joint action, while the associated measures over the state space are unknown. The second model does not require any knowledge of the transition kernel beyond the feature map, but the regression target now depends on the estimated value function, which makes sharp transition estimation more difficult.

For Linear Markov Games, \citet{xie2020learning} proposed \texttt{OMNI-VI}, which computes a coarse correlated equilibrium (CCE) from optimistic and pessimistic value estimates and achieves $\tilde{O}(d^{3/2}H^2\sqrt{K})$ regret. This is a factor of $\sqrt{dH}$ larger than the lower bound $\Omega(d\sqrt{H^3K})$ inherited from Linear MDPs \citep{zhou2021nearly,he2023nearly}. While the same gap has been closed in the single-agent setting via variance-weighted regression combined with monotone \citep{he2023nearly} or over-optimistic \citep{agarwal2023vo} value estimates, it has remained open whether this extends to Markov games:
\begin{center}
  \emph{Can a computationally efficient algorithm achieve nearly minimax optimal regret \\in Linear Markov Games?}
\end{center}

In this paper, we answer this question affirmatively. We begin by examining whether the monotonicity underlying single-agent variance-weighted methods extends to Markov games, and find that it fails fundamentally: updating the confidence bounds can cause the CCE to shift abruptly and widen the value gap, preventing monotonicity from certifying variance weights fixed in earlier episodes. Motivated by this finding, we develop a new approach based on an \emph{uncertainty envelope} that controls future value gaps without relying on monotonicity. Our contributions are summarized as follows:
\begin{itemize}[leftmargin=*]
  \item \textbf{Impossibility of monotone backups.} We prove that no equilibrium backup satisfying the two conditions used in the standard regret analysis can be monotone (Proposition~\ref{prop:impossibility}). In particular, tighter confidence bounds can enlarge the gap between the optimistic and pessimistic values by $\Omega(H)$. This strengthens the qualitative observation of \citet{feng2024improving}, and shows that the single-agent approach does not directly apply.
  \item \textbf{Algorithm based on an uncertainty envelope.} We propose \algname{} (Algorithm~\ref{alg:main}), which maximizes the estimated uncertainty over all joint actions to obtain an envelope that bounds the value gap in all future episodes. The envelope plays two roles. First, it augments the variance weights in the weighted regression so that weights fixed in earlier episodes continue to upper-bound the conditional variances of future value-estimation residuals despite equilibrium shifts. Second, an episode is used for exploration whenever its initial state has a large envelope, which keeps the expected per-episode variance overhead of the envelope within $O(H^2)$ on the remaining episodes.
  \item \textbf{Nearly minimax optimal regret.} We prove that \algname{} achieves $\tilde{O}(d\sqrt{H^3K} + d^6H^5)$ regret with high probability (Theorem~\ref{thm:main}), which matches the lower bound up to logarithmic factors when $K \gtrsim d^{10}H^7$. For i.i.d.\ initial states, it also outputs a single Markov policy pair that forms an $\epsilon$-approximate Nash equilibrium within $\tilde{O}(d^2H^3/\epsilon^2 + d^4H^4/\epsilon)$ episodes (Corollary~\ref{cor:pac}). To the best of our knowledge, \algname{} is the first computationally efficient algorithm with these guarantees for Linear Markov Games.
\end{itemize}
Table~\ref{tab:comparison} compares our result with previous work.

\begin{table}[!t]
\centering
\caption{Comparison of computationally efficient online reinforcement learning algorithms for episodic time-inhomogeneous two-player zero-sum Markov games over $K$ episodes of horizon $H$. For tabular Markov games, $S = |\cS|$, $A = |\cA|$, and $B = |\cB|$; for \texttt{Nash-UCRL}, the bound simplifies to $\tilde{O}(d\sqrt{H^3 K})$ when $d \ge H$ and $K \ge d^4 H$; for Linear Markov Games, the $\Omega(d\sqrt{H^3 K})$ lower bound holds for $d \ge 5$, $H \ge 3$, and $K \gtrsim d^2 H$.}\label{tab:comparison}
\vspace{2mm}
{\small
\setlength{\tabcolsep}{1.9pt}
\renewcommand{\arraystretch}{1.18}
\begin{tabular}{
  >{\centering\arraybackslash}m{2.82cm}
  >{\centering\arraybackslash}m{2.30cm}
  >{\centering\arraybackslash}m{5.70cm}
  >{\centering\arraybackslash}m{5.15cm}
}
\toprule
Algorithm & Model & Duality-Gap Regret & Minimax Lower Bound \\
\midrule
\texttt{Nash-VI}\par\citep{liu2021sharp} & Tabular MG & $\tilde{O}\big(\sqrt{S A B H^3 K} + \poly(S,A,B,H)\big)$ & $\Omega\big(\sqrt{S(A+B)H^3 K}\big)$\par\citep{bai2020provable} \\
\addlinespace[5pt]
\texttt{Nash-UCRL}\par\citep{chen2022almost} & Linear Mixture\par MG & $\tilde{O}\big(\sqrt{(d^2 H^3 + d H^4) K} + d^2 H^3 + d^3 H^2\big)$ & $\Omega\big(d\sqrt{H^3 K}\big)$\par\citep{chen2022almost} \\
\addlinespace[5pt]
\texttt{OMNI-VI}\par\citep{xie2020learning} & Linear MG & $\tilde{O}\big(d^{3/2} H^2 \sqrt{K}\big)$ & $\Omega\big(d\sqrt{H^3 K}\big)$\par\citep{zhou2021nearly} \\
\addlinespace[4pt]
\rowcolor{LightCyan}
\algname{}\par(Alg.~\ref{alg:main}, Thm.~\ref{thm:main}) & Linear MG & $\tilde{O}\big(d\sqrt{H^3 K} + d^6 H^5\big)$ & \rule{0pt}{3.0ex}$\Omega\big(d\sqrt{H^3 K}\big)$\par\citep{zhou2021nearly}\rule[-1.4ex]{0pt}{0pt} \\
\specialrule{\heavyrulewidth}{0pt}{0pt}
\end{tabular}%
}
\end{table}

\section{Related Work}\label{sec:related}

\paragraph{Tabular two-player zero-sum Markov games.}
Early work of \citet{wei2017online} studied online learning in average-reward stochastic games. For episodic Markov games, \citet{bai2020provable} proposed the first self-play algorithm with $\tilde{O}(\sqrt{K})$ regret. For online regret minimization, model-based \texttt{Nash-VI} \citep{liu2021sharp} achieved the horizon-optimal rate $\tilde{O}(\sqrt{S A B H^3 K} + \poly(S, A, B, H))$. On the model-free side, \citet{bai2020near} established $\tilde{O}(H^5 S A B / \epsilon^2)$ PAC sample complexity for optimistic Nash Q-learning via separately constructed certified output policies, and \citet{feng2024improving} sharpened the model-free certified-policy PAC complexity to the horizon-optimal leading order $\tilde{O}(H^3 S A B / \epsilon^2)$ with improved lower-order burn-in. Tightening the joint-action dependence from $A B$ to the information-theoretic $A + B$ scaling \citep{bai2020provable} has been achieved either with a generative model \citep{li2022minimax} or via decentralized V-learning \citep{bai2020near,jin2022v}, which provides PAC sample complexity guarantees for an output approximate Nash policy in two-player zero-sum games (and coarse or correlated equilibria in general-sum multiplayer games) rather than sublinear online regret.

\paragraph{Function approximation in Markov games.}
To scale beyond finite state spaces, \citet{xie2020learning} introduced Linear Markov Games and the \findcce{} backup operator in \texttt{OMNI-VI}, establishing $\tilde{O}(d^{3/2} H^2 \sqrt{K})$ duality-gap regret as well as $\tilde{O}(d^{3/2} H^2 \sqrt{K})$ single-player regret against an adversarial opponent. \citet{chen2022almost} studied Linear Mixture Markov Games, where transitions are linear combinations of $d$ known basis kernels $\bphi(s' \mid s, a, b)$, and proposed \texttt{Nash-UCRL}, achieving $\tilde{O}(d\sqrt{H^3 K})$ regret when $d \ge H$ and $K$ is sufficiently large by adapting variance-weighted value-targeted regression \citep{ayoub2020model,zhou2021nearly}. The two models are generally incomparable: knowing the basis kernels reduces transition estimation at each stage to a linear regression with a single fixed target, whereas in Linear Markov Games the regression target varies with the data-dependent value function, which necessitates uniform concentration over a value-function class. See Appendix~\ref{app:prelim-mixture} for a detailed comparison. For Linear Markov Games, \citet{cisneros2023finite} analyzed Nash Q-learning in the multi-player general-sum setting and established $\tilde{O}(\sqrt{d^3 H^5 K})$ regret. \citet{nayak2025achieving} studied KL-regularized zero-sum games and proved $\tilde{O}(d^{3/2} H^3 \sqrt{K})$ regret. \citet{zheng2025distributionally} studied distributionally robust general-sum Linear Markov Games, and pointed out that applying variance-weighted regression to Markov games is highly nontrivial because monotonic value functions are not available in the multi-agent case. This is precisely the obstacle that we formalize in Proposition~\ref{prop:impossibility} and overcome with the uncertainty envelope. For linear mixture models, \citet{yang2025incentivize} proposed a model-based algorithm that explores without explicit bonuses.

Beyond linear models, \citet{jin2022power} and \citet{huang2022towards} investigated general function approximation in two-player zero-sum Markov games via optimistic algorithms that are statistically efficient but computationally intractable in general, and \citet{xiong2022self} proposed a self-play posterior sampling algorithm. When specialized to Linear Markov Games, the result of \citet{jin2022power} yields $\tilde{O}(d^2 H^4 / \epsilon^2)$ sample complexity,\footnote{\citet{jin2022power} assume cumulative episode rewards in $[0, 1]$ ($\sum_{h=1}^H r_h \in [0, 1]$) and state $\tilde{O}(d^2 H^2 / \epsilon^2)$ sample complexity; rescaling to our per-stage normalization $r_h \in [0, 1]$ replaces $\epsilon$ by $\epsilon / H$ and gives $\tilde{O}(d^2 H^4 / \epsilon^2)$.} which has the optimal dependence on $d$ but not on $H$, and is not attained by a computationally efficient algorithm. Other works studied reward-free exploration with kernel and neural function approximation \citep{qiu2021reward} and representation learning in low-rank general-sum Markov games \citep{ni2023representation}. Another line of work considers independent linear function approximation, where each player has its own feature map, in order to avoid the exponential dependence on the number of players in general-sum games \citep{cui2023breaking,wang2023breaking,dai2024refined}. In the offline setting, \citet{zhong2022pessimistic} and \citet{xiong2023nearly} studied Linear Markov Games under dataset coverage assumptions. In particular, \citet{xiong2023nearly} achieved nearly minimax optimal offline sample complexity by using the Nash value $V^*$ as the reference function in a reference-advantage decomposition and controlling the advantage term under a coverage assumption on the offline dataset. Such a coverage assumption is not available in the online setting, where the learner must collect the data by itself.

\paragraph{Variance-aware learning in single-agent Linear MDPs.}
In single-agent Linear MDPs \citep{yang2019sample,jin2020provably}, \texttt{LSVI-UCB} \citep{jin2020provably} achieved $\tilde{O}(d^{3/2} H^2 \sqrt{K})$ regret, whereas \citet{zhou2021nearly} proved an $\Omega(d\sqrt{H^3 K})$ minimax lower bound and closed the gap for linear mixture MDPs via a Bernstein-type concentration inequality for vector martingales normalized by their empirical covariance matrix (\texttt{UCRL-VTR+}; see also \citealt{zhou2022computationally,zhao2023variance} for horizon-free and variance-dependent refinements). For Linear MDPs, \citet{wagenmaker2022first} obtained first-order regret guarantees via robust Catoni estimation. \citet{he2023nearly} (\texttt{LSVI-UCB++}) and \citet{agarwal2023vo} (\texttt{VO$Q$L}) closed the $\sqrt{d H}$ worst-case gap and achieved the minimax optimal $\tilde{O}(d\sqrt{H^3 K})$ regret for sufficiently large $K$. Both algorithms use variance-weighted regression and separate the optimal value function from the estimation residual \citep{azar2017minimax,zhang2020almost}, requiring the variance weight fixed at each transition to upper-bound the conditional variances of the residuals formed in later episodes. \texttt{LSVI-UCB++} ensures this property with monotone value functions and determinant-doubling updates, whereas \texttt{VO$Q$L} maintains additional over-optimistic and over-pessimistic value functions (see also \citealt{hu2022nearly}). Specifically, \texttt{LSVI-UCB++} clips each optimistic (resp.\ pessimistic) action-value estimate from above (resp.\ below) by its previous estimate before maximizing over actions, ensuring that $\hat{V}_{k,h} \le \hat{V}_{k-1, h}$ and $\check{V}_{k,h} \ge \check{V}_{k-1, h}$ so that variance weights frozen in earlier episodes bound all future estimation residuals. Because Proposition~\ref{prop:impossibility} rules out monotone coupled equilibrium backups in two-player simultaneous-move games, this mechanism does not extend to Linear Markov Games, and we develop a different one.

\section{Preliminaries}\label{sec:setting}

\paragraph{Notation.}
For any positive integer $N$, we write $[N] \coloneqq \{1, 2, \dots, N\}$. For real numbers $x, u, v \in \RR$ with $u \le v$, we define $(x)_+ \coloneqq \max\{x, 0\}$ and $[x]_{[u, v]} \coloneqq \min\{\max\{x, u\}, v\}$. We denote by $\ind\{\cdot\}$ the $\{0, 1\}$-valued indicator function and by $\Delta(\cX)$ the probability simplex over any finite set $\cX$. Boldface lowercase and uppercase letters denote vectors and matrices, respectively; $\Ib_d$ denotes the $d \times d$ identity matrix and $\zero$ denotes the zero vector or matrix of conformable dimension. For $\xb, \yb \in \RR^d$, $\dotp{\xb}{\yb} \coloneqq \xb^\top \yb$ denotes the standard inner product and $\norm{\xb}_2 \coloneqq \sqrt{\xb^\top \xb}$ the Euclidean norm. For symmetric matrices $\Ab, \Bb \in \RR^{d \times d}$, we write $\Ab \succeq \Bb$ (resp.\ $\Ab \succ \Bb$) if $\Ab - \Bb$ is positive semidefinite (resp.\ positive definite), and for $\Ab \succeq \zero$ we write $\norm{\xb}_{\Ab} \coloneqq \sqrt{\xb^\top \Ab \xb}$. We denote by $\tr(\Ab)$, $\det(\Ab)$, and $\norm{\Ab}_F$ the trace, determinant, and Frobenius norm of $\Ab$. Standard asymptotic notation $O(\cdot), \Omega(\cdot), \Theta(\cdot)$ hides absolute constants, we write $x \lesssim y$ (resp.\ $x \gtrsim y$) for $x = O(y)$ (resp.\ $x = \Omega(y)$), and $\tilde{O}(\cdot)$ additionally hides polylogarithmic factors in $(d, H, K, \delta^{-1})$.

\paragraph{Two-player zero-sum Markov games.}
An episodic two-player zero-sum Markov game is specified by a tuple $\cM = (\cS, \cA, \cB, H, \{\PP_h\}_{h=1}^H,\allowbreak \{r_h\}_{h=1}^H)$, where $\cS$ is a measurable (possibly infinite) state space, $\cA$ and $\cB$ are the finite action spaces of Player~1 (the maximizer) and Player~2 (the minimizer), $H$ is the episode horizon, $\PP_h(\cdot \mid s, a, b)$ is the transition kernel at stage $h \in [H]$, and $r_h : \cS \times \cA \times \cB \to [0, 1]$ is the deterministic reward paid by Player~2 to Player~1. Throughout, we fix a deterministic lexicographic ordering on $\cA \times \cB$ to break ties uniquely.

A central learner controls both players in self-play over $K$ episodes. At the start of episode $k \in [K]$, the environment reveals an initial state $s_1^k \in \cS$, which may depend arbitrarily on the interaction history, and the learner commits to a (possibly correlated) Markov joint policy $\pi^k = \{\pi_h^k\}_{h=1}^H$ with $\pi_h^k : \cS \to \Delta(\cA \times \cB)$. At each stage $h \in [H]$, the learner draws $(a_h^k, b_h^k) \sim \pi_h^k(\cdot \mid s_h^k)$, receives $r_h(s_h^k, a_h^k, b_h^k)$, and observes $s_{h+1}^k \sim \PP_h(\cdot \mid s_h^k, a_h^k, b_h^k)$.

\paragraph{Value functions and duality-gap regret.}
A Markov joint policy $\pi = \{\pi_h\}_{h=1}^H$ induces the marginal policies $\mu = \{\mu_h\}_{h=1}^H$ of Player~1 and $\nu = \{\nu_h\}_{h=1}^H$ of Player~2 via
\begin{align}\label{eq:marginals}
  \mu_h(a \mid s) \coloneqq \sum_{b \in \cB} \pi_h(a, b \mid s), \qquad
  \nu_h(b \mid s) \coloneqq \sum_{a \in \cA} \pi_h(a, b \mid s),
\end{align}
and we write $\pi = \mu \times \nu$ when $\pi_h(a, b \mid s) = \mu_h(a \mid s)\nu_h(b \mid s)$ for all $(s, a, b, h)$. The value function of $\pi$ is $V_h^\pi(s) \coloneqq \EE_\pi\big[\sum_{h'=h}^H r_{h'}(s_{h'}, a_{h'}, b_{h'}) \bigm| s_h = s\big]$. The best-response values against $\nu$ and $\mu$ and the Nash equilibrium value are, respectively,
\begin{align*}
  V_h^{\dagger, \nu}(s) &\coloneqq \sup_{\mu'} V_h^{\mu' \times \nu}(s), \qquad
  V_h^{\mu, \dagger}(s) \coloneqq \inf_{\nu'} V_h^{\mu \times \nu'}(s), \\
  V_h^*(s) &\coloneqq \sup_{\mu'} \inf_{\nu'} V_h^{\mu' \times \nu'}(s) = \inf_{\nu'} \sup_{\mu'} V_h^{\mu' \times \nu'}(s),
\end{align*}
with the convention that all values vanish at stage $H + 1$. These functions satisfy the Bellman equations stated in Appendix~\ref{app:prelim-bellman}, as well as $0 \le V_h^{\mu, \dagger}(s) \le V_h^*(s) \le V_h^{\dagger, \nu}(s) \le H$. For any matrix $M \in \RR^{|\cA| \times |\cB|}$ and $\pi_0 \in \Delta(\cA \times \cB)$, we write $\DD_{\pi_0}[M] \coloneqq \sum_{a \in \cA}\sum_{b \in \cB} \pi_0(a, b) M(a, b)$, and denote the minimax value of the zero-sum matrix game $M$ by
\begin{align*}
  \val(M) \coloneqq \max_{\mu_0 \in \Delta(\cA)} \min_{\nu_0 \in \Delta(\cB)} \DD_{\mu_0 \times \nu_0}[M] = \min_{\nu_0 \in \Delta(\cB)} \max_{\mu_0 \in \Delta(\cA)} \DD_{\mu_0 \times \nu_0}[M],
\end{align*}
which is well defined by von Neumann's minimax theorem. For any bounded measurable $V : \cS \to \RR$, we define the transition expectation and the conditional variance by
\begin{align}\label{eq:cond-var-op}
  [\PP_h V](s, a, b) \coloneqq \EE_{s' \sim \PP_h(\cdot \mid s, a, b)}\big[V(s')\big], \qquad
  [\VV_h V](s, a, b) \coloneqq [\PP_h V^2](s, a, b) - \big([\PP_h V](s, a, b)\big)^2.
\end{align}

\begin{definition}[Duality-Gap Regret]\label{def:regret}
The cumulative Nash duality-gap regret of the learner over $K$ episodes is
\begin{align}\label{eq:def-regret}
  \Regret(K) \coloneqq \sum_{k=1}^K \Big(V_1^{\dagger, \nu^k}(s_1^k) - V_1^{\mu^k, \dagger}(s_1^k)\Big),
\end{align}
where $(\mu^k, \nu^k)$ are the marginal policies \eqref{eq:marginals} of the joint policy $\pi^k$ executed during episode $k$.
\end{definition}

Each summand in \eqref{eq:def-regret} is nonnegative and vanishes if and only if $(\mu^k, \nu^k)$ is a Nash equilibrium from $s_1^k$ (see Appendix~\ref{app:prelim-regret}).

\paragraph{Linear Markov games.}
We assume that the transition kernels and reward functions are linear in a known joint feature map \citep{xie2020learning}.

\begin{assumption}[Linear Markov Game Structure]\label{ass:linear-mg}
There exists a measurable joint feature map $\bphi : \cS \times \cA \times \cB \to \RR^d$ ($d \ge 1$) such that for every stage $h \in [H]$, there exist $d$ unknown signed measures $\btheta_h = (\theta_{h,1}, \dots, \theta_{h,d})^\top$ over $\cS$ and a reward vector $\btheta_{r,h} \in \RR^d$ satisfying \eqref{eq:linear-mg} below for all $(s, a, b) \in \cS \times \cA \times \cB$:
\begin{align}\label{eq:linear-mg}
  \PP_h(\cdot \mid s, a, b) = \dotp{\bphi(s, a, b)}{\btheta_h(\cdot)}, \qquad
  r_h(s, a, b) = \dotp{\bphi(s, a, b)}{\btheta_{r,h}} \in [0, 1].
\end{align}
Moreover, $\norm{\bphi(s, a, b)}_2 \le 1$ for all $(s, a, b) \in \cS \times \cA \times \cB$, $\norm{\btheta_{r,h}}_2 \le \sqrt{d}$, and for every $D > 0$ and every measurable function $V : \cS \to [0, D]$, the integrated parameter vector $\wb_h(V) \coloneqq \int_{\cS} V(s')\ud\btheta_h(s') \in \RR^d$ satisfies $\norm{\wb_h(V)}_2 \le D\sqrt{d}$. Following standard convention \citep{chen2022almost,he2023nearly}, the learner knows $\bphi$, $\{r_h\}_{h=1}^H$, $d$, $H$, and $K$, while $\{\btheta_h\}_{h=1}^H$ are unknown.
\end{assumption}

\citet{xie2020learning} impose a signed-total-mass condition $\norm{\btheta_h(\cS)}_2 \le \sqrt{d}$ and estimate $\btheta_{r,h}$ when rewards are unknown. Under Assumption~\ref{ass:linear-mg}, we abbreviate $\bphi_h^k \coloneqq \bphi(s_h^k, a_h^k, b_h^k)$ for all $(k, h) \in [K] \times [H]$. For any stage $h \in [H]$ and any measurable function $V : \cS \to [0, H]$, both the first and second moments of $V(s')$ are linear in $\bphi(s, a, b)$ \citep{he2023nearly}, with $\norm{\wb_h(V)}_2 \le H\sqrt{d}$, $\norm{\wb_h(V^2)}_2 \le H^2\sqrt{d}$, and
\begin{align}\label{eq:linear-moments}
  [\PP_h V](s, a, b) = \dotp{\wb_h(V)}{\bphi(s, a, b)}, \qquad
  [\PP_h V^2](s, a, b) = \dotp{\wb_h(V^2)}{\bphi(s, a, b)}.
\end{align}
When $|\cB| = 1$, Assumption~\ref{ass:linear-mg} and Definition~\ref{def:regret} reduce to online regret minimization in a single-agent Linear MDP \citep{jin2020provably,he2023nearly}, and when $\cS, \cA, \cB$ are finite with indicator features $\bphi(s, a, b) = \eb_{(s,a,b)} \in \RR^{|\cS||\cA||\cB|}$, Assumption~\ref{ass:linear-mg} recovers tabular zero-sum Markov games with $d = |\cS||\cA||\cB|$ \citep{bai2020provable,xie2020learning}.

\section{Technical Challenges}\label{sec:tech-overview}

This section explains the intuition behind our algorithm. We first review how \texttt{LSVI-UCB++} \citep{he2023nearly} achieves the optimal regret in Linear MDPs (Section~\ref{sec:overview-single}). We then show why its key ingredient, the monotonicity of the value estimates, fails in Markov games (Section~\ref{sec:overview-barrier}). Our solution is presented in Section~\ref{sec:algorithm}. Throughout the remainder of the paper, $\delta \in (0, 1)$ denotes the target failure probability, and we write $\iota \coloneqq \max\{1, \ln(1 + H^2 K / d)\}$ and $\iota_\delta \coloneqq \ln(e d H K / \delta)$ for logarithmic factors.

\subsection{How Variance-Weighted Regression Achieves Optimality in Linear MDPs}\label{sec:overview-single}

We first review the main ideas of \texttt{LSVI-UCB++} \citep{he2023nearly}. We keep the notation of Markov games, and the single-agent setting corresponds to $|\cB| = 1$. We ignore logarithmic factors in this section.

\paragraph{The cost of covering.}
Least-squares value iteration estimates $\PP_h \hat{V}_{k,h+1}$ by regressing the observed values $\hat{V}_{k,h+1}(s_{h+1}^i)$ onto the features $\bphi_h^i$ of past episodes $i < k$. If $\hat{V}_{k,h+1}$ were a fixed function, then the confidence radius of this regression would be $\tilde{O}(H\sqrt{d})$. However, $\hat{V}_{k,h+1}$ is computed from the same data, and the standard remedy is uniform concentration over a class that contains all possible value estimates. Since the exploration bonus depends on a $d \times d$ matrix, the metric entropy of this class is $\tilde{O}(d^2)$, which enlarges the confidence radius to $\tilde{O}(dH)$. This is the source of the extra factor of $\sqrt{d}$ in the regret of \texttt{LSVI-UCB} \citep{jin2020provably} and \texttt{OMNI-VI} \citep{xie2020learning}. The extra factor of $\sqrt{H}$ arises because the noise at every stage is bounded by its range $H$, although the conditional variances of the value function sum to only $O(H^2)$ over an entire episode. This factor is removed by variance-weighted regression, where the sample $(s_h^i, a_h^i, b_h^i)$ has weight $\sigma_{i,h}^{-2}$ and $\sigma_{i,h}^2$ is an upper bound on the conditional variance.

\paragraph{Separating the optimal value function.}
To remove the extra factor of $\sqrt{d}$, the value estimate is decomposed as
\begin{align*}
  \hat{V}_{k,h+1} = V_{h+1}^* + \big(\hat{V}_{k,h+1} - V_{h+1}^*\big).
\end{align*}
The first term $V_{h+1}^*$ is a fixed function. It requires no covering argument, and contributes only $\tilde{O}(\sqrt{d})$ to the confidence radius of the weighted regression. The second term is random and still requires covering, but it is small when the value estimate is accurate. If its conditional variance is at most $\sigma_{i,h}^2 / d^2$, then by Bernstein's inequality, its contribution to the confidence radius is of order
\begin{align*}
  \sqrt{\underbrace{d^{-2}}_{\text{normalized variance}} \cdot \underbrace{d}_{\text{dimension}} \cdot \underbrace{d^2}_{\text{covering}}} = \sqrt{d}.
\end{align*}
Therefore, the small variance cancels the cost of covering, and the total confidence radius is $\tilde{O}(\sqrt{d})$.

\paragraph{Monotonicity.}
It remains to ensure that the variance of the second term is small. The difficulty is that the weight $\sigma_{i,h}$ is fixed in episode $i$, but the sample is reused in all later episodes. We therefore need
\begin{align}\label{eq:future-var-req}
  \big[\VV_h(\hat{V}_{k,h+1} - V_{h+1}^*)\big](s_h^i, a_h^i, b_h^i) \le \frac{\sigma_{i,h}^2}{d^2} \qquad \text{for all later episodes } k > i,
\end{align}
where $V_{h+1}^*$ is unknown and $\hat{V}_{k,h+1}$ has not been computed in episode $i$. \texttt{LSVI-UCB++} resolves this issue by clipping each fresh upper and lower action-value confidence bound against its previous estimate, $\overline{Q}_{k,h}(s, a) = \min\{\overline{Q}_{k-1, h}(s, a), \dots\}$ and $\underline{Q}_{k,h}(s, a) = \max\{\underline{Q}_{k-1, h}(s, a), \dots\}$, before maximizing over $a \in \cA$, ensuring that $\hat{V}_{k,h+1} \le \hat{V}_{k-1, h+1}$ and $\check{V}_{k,h+1} \ge \check{V}_{k-1, h+1}$. Consequently,
\begin{align*}
  0 \le \hat{V}_{k,h+1} - V_{h+1}^* \le \hat{V}_{i,h+1} - \check{V}_{i,h+1} \qquad \text{for all } k \ge i,
\end{align*}
so the gap in episode $i$ controls the estimation error in all future episodes and can be used to choose $\sigma_{i,h}$. Because taking historical minima across updates enlarges the value function class, \texttt{LSVI-UCB++} updates its value estimates only $\tilde{O}(d H)$ times, multiplying the single-step $\tilde{O}(d^2)$ metric entropy by the $\tilde{O}(d H)$ update count (and scaling its variance divisor accordingly); by contrast, our envelope construction in Section~\ref{sec:algorithm} avoids historical clipping altogether and retains a rounded value class of log-cardinality $\tilde{O}(d^2)$.

\subsection{Why Monotonicity Fails in Markov Games: Equilibrium Jumping}\label{sec:overview-barrier}

We now explain why the monotonic design does not extend to Markov games.

\paragraph{The duality gap involves both policies.}
In a Markov game, the episode regret $V_1^{\dagger, \nu^k}(s_1^k) - V_1^{\mu^k, \dagger}(s_1^k)$ depends on the executed marginals $(\mu^k, \nu^k)$ of both players. Given valid Bellman confidence matrices $0 \le \underline{Q}_{k,h}(s, \cdot, \cdot) \le \overline{Q}_{k,h}(s, \cdot, \cdot) \le H$ at state $s \in \cS$, bounding this regret along the trajectory of $\pi^k$ via optimistic--pessimistic unrolling relies on two coupled backup conditions:
\begin{align}
  \max_{a \in \cA} \sum_{b \in \cB} \nu_h^k(b \mid s)\overline{Q}_{k,h}(s, a, b) \le \hat{V}_{k,h}(s), &\qquad
  \min_{b \in \cB} \sum_{a \in \cA} \mu_h^k(a \mid s)\underline{Q}_{k,h}(s, a, b) \ge \check{V}_{k,h}(s), \label{eq:coupled-br}\\
  \hat{V}_{k,h}(s) - \check{V}_{k,h}(s) &\le \DD_{\pi_h^k(\cdot \mid s)}\big[\overline{Q}_{k,h}(s, \cdot, \cdot) - \underline{Q}_{k,h}(s, \cdot, \cdot)\big]. \label{eq:coupled-unroll}
\end{align}
Condition~\eqref{eq:coupled-br} yields $\check{V}_{k,1}(s_1^k) \le V_1^{\mu^k, \dagger}(s_1^k) \le V_1^{\dagger, \nu^k}(s_1^k) \le \hat{V}_{k,1}(s_1^k)$ by backward induction, while \eqref{eq:coupled-unroll} charges the value gap to the expected confidence width under $\pi_h^k(\cdot \mid s)$ so that $\hat{V}_{k,1}(s_1^k) - \check{V}_{k,1}(s_1^k)$ telescopes into single-step bonuses along the realized trajectory.

In a single-agent MDP ($|\cB| = 1$), the comparator $V_1^*$ is fixed rather than an opponent best response, so $\hat{V}_{k,h} = \max_a \overline{Q}_{k,h}(\cdot, a)$ and $\check{V}_{k,h} = \max_a \underline{Q}_{k,h}(\cdot, a)$ can be computed separately; both are maxima over actions and hence monotone, with $\check{V}_{k,h}$ used solely to bound the residual since
\begin{align*}
  0 \le \hat{V}_{k,h} - V_h^* \le \hat{V}_{k,h} - \check{V}_{k,h}.
\end{align*}
In a Markov game, setting $\hat{V}_{k,h}(s) = \val(\overline{Q}_{k,h}(s, \cdot, \cdot))$ and $\check{V}_{k,h}(s) = \val(\underline{Q}_{k,h}(s, \cdot, \cdot))$ preserves monotonicity, and \eqref{eq:coupled-br} holds when Player~1 plays a maximin strategy $\check{\mu}_h^k(\cdot \mid s)$ of $\underline{Q}_{k,h}(s, \cdot, \cdot)$ while Player~2 plays a minimax strategy $\hat{\nu}_h^k(\cdot \mid s)$ of $\overline{Q}_{k,h}(s, \cdot, \cdot)$. However, $\check{\mu}_h^k$ hedges against low entries of $\underline{Q}_{k,h}$ whereas $\hat{\nu}_h^k$ hedges against high entries of $\overline{Q}_{k,h}$, so both players steer away from high-uncertainty actions: the executed product policy $\check{\mu}_h^k \times \hat{\nu}_h^k$ can place all mass on already well-explored entries where $\overline{Q}_{k,h} - \underline{Q}_{k,h}$ is small or zero even while unexplored entries keep $\hat{V}_{k,h}(s) - \check{V}_{k,h}(s) > 0$, violating \eqref{eq:coupled-unroll}. Existing algorithms \citep{bai2020near,xie2020learning} instead compute a \emph{coarse correlated equilibrium} (CCE) of the general-sum game $(\overline{Q}_{k,h}, -\underline{Q}_{k,h})$ via \findcce{} (Algorithm~\ref{alg:find-cce} in Appendix~\ref{app:find-cce}), which satisfies \eqref{eq:coupled-br} and achieves equality in \eqref{eq:coupled-unroll}.

\paragraph{Equilibrium jumping.}
Unlike the maximum over actions, no coupled backup satisfying \eqref{eq:coupled-br}--\eqref{eq:coupled-unroll} can be monotone. For any $\xi \in (0, H / 7]$, consider a state $s'$ with $\cA = \{a_1, a_2\}$ and $\cB = \{b_1, b_2\}$ where tightening only row~$a_1$ of the upper confidence matrix by $3\xi$ transforms $(\overline{M}, \underline{M})$ into $(\overline{M}', \underline{M}')$:
\begin{align}\label{eq:jump-matrices}
  \underline{M} = \underline{M}' \coloneqq \begin{pmatrix} \xi & 2\xi \\ \xi & 0 \end{pmatrix}, \qquad
  \overline{M} \coloneqq \begin{pmatrix} 4\xi & H \\ 3\xi & H - 2\xi \end{pmatrix}, \qquad
  \overline{M}' \coloneqq \begin{pmatrix} \xi & H - 3\xi \\ 3\xi & H - 2\xi \end{pmatrix}.
\end{align}

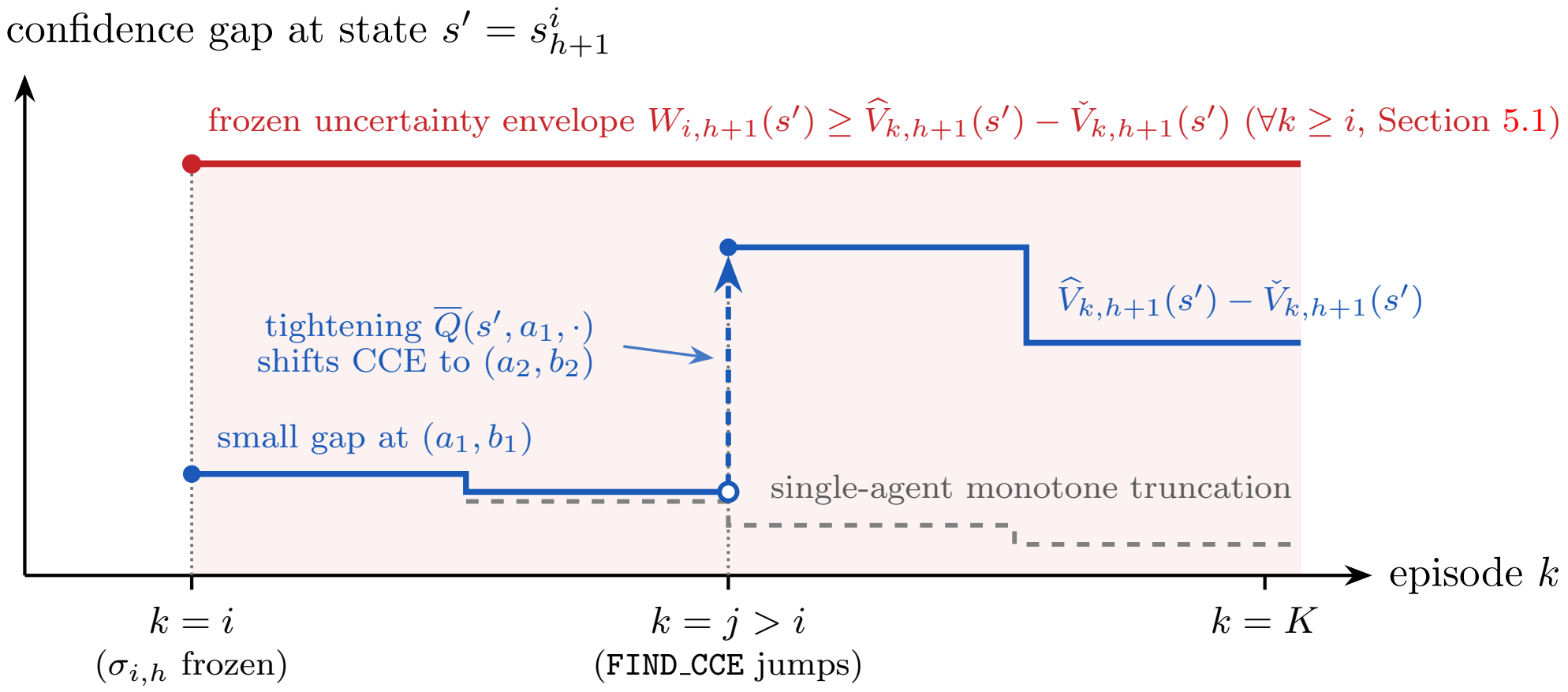
\begin{figure}[!t]
\centering
\begin{tikzpicture}[x=1cm, y=1cm, >=Stealth]
  \fill[EnvRed!6] (2.3, 0.7) rectangle (11.6, 4.15);

  \draw[->, line width=0.8pt] (0.9, 0.7) -- (12.2, 0.7) node[right, font=\small] {episode $k$};
  \draw[->, line width=0.8pt] (0.9, 0.7) -- (0.9, 4.9) node[above right, xshift=-3mm, font=\small] {confidence gap at state $s' = s_{h+1}^i$};

  \draw[densely dotted, black!55, line width=0.7pt] (2.3, 0.7) -- (2.3, 4.15);
  \draw[densely dotted, black!55, line width=0.7pt] (6.8, 0.7) -- (6.8, 3.45);

  \draw[line width=0.8pt] (2.3, 0.7) -- (2.3, 0.58) node[below, align=center, font=\footnotesize] {$k = i$\\[-1pt]{\scriptsize ($\sigma_{i,h}$ frozen)}};
  \draw[line width=0.8pt] (6.8, 0.7) -- (6.8, 0.58) node[below, align=center, font=\footnotesize] {$k = j > i$\\[-1pt]{\scriptsize (\findcce{} jumps)}};
  \draw[line width=0.8pt] (11.3, 0.7) -- (11.3, 0.58) node[below, font=\footnotesize] {$k = K$};

  \draw[dashed, black!50, line width=1.1pt]
    (2.3, 1.55) -- (4.6, 1.55) -- (4.6, 1.32) -- (6.8, 1.32) -- (6.8, 1.12) -- (9.2, 1.12) -- (9.2, 0.96) -- (11.6, 0.96);
  \node[above right, font=\scriptsize, text=black!65] at (7.02, 1.16) {single-agent monotone truncation};

  \draw[JumpBlue, line width=1.4pt] (2.3, 1.55) -- (4.6, 1.55) -- (4.6, 1.40) -- (6.8, 1.40);
  \draw[->, JumpBlue, densely dashed, line width=1.3pt] (6.8, 1.44) -- (6.8, 3.38);
  \draw[JumpBlue, line width=1.4pt] (6.8, 3.45) -- (9.3, 3.45) -- (9.3, 2.65) -- (11.6, 2.65);
  \fill[JumpBlue] (2.3, 1.55) circle (2.1pt);
  \draw[JumpBlue, fill=white, line width=1.1pt] (6.8, 1.40) circle (2.1pt);
  \fill[JumpBlue] (6.8, 3.45) circle (2.1pt);

  \node[above right, font=\scriptsize, text=JumpBlue] at (2.38, 1.57) {small gap at $(a_1, b_1)$};
  \node[anchor=east, align=right, font=\scriptsize, text=JumpBlue] at (5.82, 2.65) {tightening $\overline{Q}(s', a_1, \cdot)$\\[-1pt]shifts CCE to $(a_2, b_2)$};
  \draw[->, JumpBlue!80, line width=0.65pt] (5.92, 2.62) -- (6.68, 2.52);
  \node[above right, font=\scriptsize, text=JumpBlue] at (9.42, 2.70) {$\hat{V}_{k,h+1}(s') - \check{V}_{k,h+1}(s')$};

  \draw[EnvRed, line width=1.6pt] (2.3, 4.15) -- (11.6, 4.15);
  \fill[EnvRed] (2.3, 4.15) circle (2.3pt);
  \node[above right, font=\scriptsize, text=EnvRed] at (2.30, 4.20) {frozen uncertainty envelope $W_{i,h+1}(s') \ge \hat{V}_{k,h+1}(s') - \check{V}_{k,h+1}(s')$ ($\forall k \ge i$, Section~\ref{sec:alg-envelope})};
\end{tikzpicture}
\caption{Illustration of equilibrium jumping and envelope upper-bounding at a state $s' = s_{h+1}^i$ visited in past episode $i$. Unlike single-agent \texttt{LSVI-UCB++} (dashed gray), tightening $\overline{Q}$ along row $a_1$ at a future episode $j > i$ can cause \findcce{} to jump onto an unexplored joint action $(a_2, b_2)$ with a much larger gap $\hat{V}_{j,h+1}(s') - \check{V}_{j,h+1}(s')$ (solid blue, Proposition~\ref{prop:impossibility}). Maximizing estimated uncertainty over all joint actions at episode $i$ produces a frozen upper envelope $W_{i,h+1}(s')$ (solid red) that caps every future jump for $k \ge i$.}\label{fig:envelope}
\end{figure}

Here entry $(a_1, b_1)$ is well explored whereas column~$b_2$ remains highly uncertain. On $(\overline{M}', \underline{M}')$, separate minimax backups exhibit the mismatch above and violate \eqref{eq:coupled-unroll}: $\hat{\nu}(b_1) = 1$ is the unique minimax column strategy of $\overline{M}'$ ($\val(\overline{M}') = 3\xi$, avoiding the large entries in column~$b_2$), while every maximin row strategy $\check{\mu}$ of $\underline{M}'$ ($\val(\underline{M}') = \xi$, avoiding $\underline{M}'(a_2, b_2) = 0$) satisfies $\check{\mu}(a_1) \ge 1/2$, giving
\begin{align*}
  \DD_{\check{\mu} \times \hat{\nu}}\big[\overline{M}' - \underline{M}'\big]
  = 2\xi\big(1 - \check{\mu}(a_1)\big)
  \le \xi
  < 2\xi
  = \val(\overline{M}') - \val(\underline{M}')
\end{align*}
(and zero expected width when $\check{\mu}(a_1) = 1$). Now consider any coupled backup satisfying \eqref{eq:coupled-br}--\eqref{eq:coupled-unroll}:
\begin{itemize}[leftmargin=*]
  \item \emph{Before tightening, on $(\overline{M}, \underline{M})$.} Row~$a_1$ strictly dominates row~$a_2$ in $\overline{M}$ ($4\xi > 3\xi$ and $H > H - 2\xi$), and against row~$a_1$ Player~2 strictly prefers column~$b_1$ in $\underline{M}$ ($\xi < 2\xi$). Iterated strict dominance concentrates the equilibrium on $(a_1, b_1)$, yielding $\pi(a_1, b_1) = 1$ and $(\hat{V}, \check{V}) = (4\xi, \xi)$ with gap $3\xi$.
  \item \emph{After tightening row~$a_1$ by $3\xi$, on $(\overline{M}', \underline{M}')$.} Decreasing $\overline{M}(a_1, \cdot)$ by $3\xi$ reverses Player~1's row comparison: row~$a_2$ now strictly dominates row~$a_1$ in $\overline{M}'$ ($3\xi > \xi$ and $H - 2\xi > H - 3\xi$), and against row~$a_2$ Player~2 strictly prefers column~$b_2$ to $b_1$ in $\underline{M}'$ ($0 < \xi$). The equilibrium jumps to the poorly explored entry $(a_2, b_2)$, forcing $\pi'(a_2, b_2) = 1$ and $(\hat{V}', \check{V}') = (H - 2\xi, 0)$ with gap $H - 2\xi$.
\end{itemize}
Proposition~\ref{prop:impossibility} (Appendix~\ref{app:impossibility}) verifies that \eqref{eq:coupled-br}--\eqref{eq:coupled-unroll} admit no other choice of $(\pi, \hat{V}, \check{V})$ or $(\pi', \hat{V}', \check{V}')$ on \eqref{eq:jump-matrices}. Thus an arbitrarily small $3\xi$ tightening shifts the equilibrium from $(a_1, b_1)$ to $(a_2, b_2)$ and enlarges the value gap by $H - 5\xi \to H$ as $\xi \downarrow 0$ (Figure~\ref{fig:envelope}; cf.\ \citealt{feng2024improving}).

This jump prevents the current CCE gap from certifying \eqref{eq:future-var-req}. Suppose $(s_h^i, a_h^i, b_h^i)$ in episode~$i$ transitions with probability $1/2$ each to a state $s'_1$ realizing \eqref{eq:jump-matrices} with true payoff $\underline{M}$ (so $V_{h+1}^*(s'_1) = \xi$) and an absorbed state $s'_0$ with exact values $\hat{V}(s'_0) = \check{V}(s'_0) = V_{h+1}^*(s'_0) = 0$. Before tightening, $\hat{V}_{i,h+1} - V_{h+1}^*$ takes values $\{3\xi, 0\}$, and after tightening at episode $k > i$, $\hat{V}_{k,h+1} - V_{h+1}^*$ takes values $\{H - 3\xi, 0\}$, so at $(s_h^i, a_h^i, b_h^i)$,
\begin{align*}
  \big[\VV_h(\hat{V}_{i,h+1} - V_{h+1}^*)\big] = \frac{9\xi^2}{4}, \quad
  H\big[\PP_h(\hat{V}_{i,h+1} - \check{V}_{i,h+1})\big] = \frac{3 H \xi}{2}, \quad
  \big[\VV_h(\hat{V}_{k,h+1} - V_{h+1}^*)\big] = \frac{(H - 3\xi)^2}{4}.
\end{align*}
As $\xi \downarrow 0$, the current gap bound $3 H \xi / 2$ vanishes, whereas the future residual variance approaches $H^2 / 4$; thus no $(d, H)$-dependent multiple of the former can control the latter as required by \eqref{eq:future-var-req}. Historical clipping fails as well: entrywise action-value clipping leaves $(\overline{M}', \underline{M}')$ unchanged since $\overline{M}' = \min\{\overline{M}, \overline{M}'\}$ and $\underline{M}' = \max\{\underline{M}, \underline{M}'\}$, while clipping the backed-up values directly gives $\min\{\hat{V}, \hat{V}'\} = 4\xi$ and $\max\{\check{V}, \check{V}'\} = \xi$. Under $\pi'(a_2,b_2) = 1$, however, \eqref{eq:coupled-br} requires $\hat{V}' \ge H - 2\xi$ and $\check{V}' \le 0$.

\section{Algorithm Design}\label{sec:algorithm}

In this section, we present \algname{} (Algorithm~\ref{alg:main}). In single-agent \texttt{LSVI-UCB++}, a single pair $(\hat{V}_{k,h}, \check{V}_{k,h})$ both guides play and monotonically bounds future estimation errors, a combination ruled out in Markov games by Proposition~\ref{prop:impossibility}. Our central idea is to decouple these two roles: \algname{} leaves the CCE value estimates $(\hat{V}_{k,h}, \check{V}_{k,h})$ unclipped so that both equilibrium backup conditions of Section~\ref{sec:overview-barrier} hold, and maintains a separate \emph{uncertainty envelope} $W_{k,h} : \cS \to [0, H]$ on the same variance-weighted covariance matrix $\bSigma_{k,h}$ to upper-bound future value gaps across all joint actions (Section~\ref{sec:alg-envelope}). In Section~\ref{sec:alg-variance-explore}, this envelope both augments the variance weight $\sigma_{k,h}$ to certify \eqref{eq:future-var-req} across future equilibrium shifts and triggers full-episode exploration whenever $W_{k,1}(s_1^k) > \varepsilon_1$ at the initial state, keeping its expected variance overhead within $O(H^2)$ on normal episodes.

Algorithm~\ref{alg:main} recomputes the regression vectors, rounded parameters, value functions, and policies only in \emph{update episodes} (Line~\ref{line:det-switch}), carrying them forward on intermediate episodes (Line~\ref{line:carry}) while continuing to update $\bSigma_{k,h}$ with each observed transition (Line~\ref{line:sigma-update}). Throughout, we denote by $\bar{k} \le k$ the most recent update episode, i.e., the value of $k_{\mathrm{last}}$ during episode $k$. We set the exploration threshold to $\varepsilon_1 = d^{-2}$, specify the confidence radius $\beta$ and discretization accuracy $\varepsilon_0$ in Appendix~\ref{section:proof_main}, and discuss the implementation details in Section~\ref{sec:alg-details}.

\begin{algorithm}[!ht]
\caption{\algname{}: Uncertainty-Envelope CCE-LSVI for Linear Markov Games}\label{alg:main}
\begin{algorithmic}[1]
  \REQUIRE Exploration threshold $\varepsilon_1 > 0$; confidence radius $\beta > 0$; discretization accuracy $\varepsilon_0 > 0$.
  \STATE Initialize $\bSigma_{1,h} \leftarrow H^{-2}\Ib_d$, $W_{k,H+1} \equiv 0$, $\hat{V}_{k,H+1} \equiv 0$, $\check{V}_{k,H+1} \equiv 0$ for all $(h, k)$, and $k_{\mathrm{last}} \leftarrow 0$.
  \FOR{episode $k = 1, 2, \dots, K$}
    \algcomment{Rare switching (Section~\ref{sec:alg-details})}
    \IF{$k = 1$ \textbf{or} $\exists h' \in [H]$ with $\det(\bSigma_{k,h'}) \ge 2\det(\bSigma_{k_{\mathrm{last}}, h'})$} \label{line:det-switch}
      \STATE Set $k_{\mathrm{last}} \leftarrow k$.
      \FOR{stage $h = H, H-1, \dots, 1$}
        \algcomment{Weighted regression and outward rounding (Sections~\ref{sec:alg-envelope} and~\ref{sec:alg-details})}
        \STATE Compute $\hat{\ub}_{k,h}, \tilde{\wb}_{k,h}, \hat{\wb}_{k,h}, \check{\wb}_{k,h}$ via \eqref{eq:u-wtilde-def}--\eqref{eq:w-hat-check-def}. \label{line:reg}
        \STATE Round $(\hat{\ub}_{k,h}, \hat{\wb}_{k,h}, \check{\wb}_{k,h}, \bSigma_{k,h}^{-1})$ to $(\ub_{k,h}^+, \wb_{k,h}^+, \wb_{k,h}^-, \tilde{\bSigma}_{k,h}^{-1})$ via \eqref{eq:scalar-round}. \label{line:round}
        \algcomment{Uncertainty envelope and equilibrium backup (Section~\ref{sec:alg-envelope})}
        \STATE Define $U_{k,h}, \tilde{Q}_{k,h}^+, \tilde{Q}_{k,h}^-$ via \eqref{eq:U-round-def}, \eqref{eq:Qplus-round-def}, and \eqref{eq:Qminus-round-def}. \label{line:U-def}
        \STATE Set $W_{k,h}(s) \leftarrow \max_{a, b} U_{k,h}(s, a, b)$ and $\pi_h^{\mathrm{exp}, k}(s) \leftarrow \min\argmax_{a, b} U_{k,h}(s, a, b)$ via \eqref{eq:W-def}. \label{line:W-def}
        \STATE Set $(\pi_h^{\mathrm{cce}, k}(\cdot \mid s), \hat{V}_{k,h}(s), \check{V}_{k,h}(s)) \leftarrow \findcce\big(\tilde{Q}_{k,h}^+(s, \cdot, \cdot), \tilde{Q}_{k,h}^-(s, \cdot, \cdot)\big)$ (Algorithm~\ref{alg:find-cce}). \label{line:cce}
      \ENDFOR
    \ELSE
      \STATE Set $(U_{k,h}, W_{k,h}, \pi_h^{\mathrm{exp}, k}, \tilde{Q}_{k,h}^+, \tilde{Q}_{k,h}^-, \pi_h^{\mathrm{cce}, k}, \hat{V}_{k,h}, \check{V}_{k,h}) \leftarrow (U_{k_{\mathrm{last}}, h}, \dots, \check{V}_{k_{\mathrm{last}}, h})$ for all $h \in [H]$. \label{line:carry}
    \ENDIF
    \STATE Observe initial state $s_1^k$.
    \algcomment{Exploration test at the initial state (Section~\ref{sec:alg-variance-explore})}
    \IF{$W_{k,1}(s_1^k) > \varepsilon_1$}
      \STATE Set $\pi_h^k \leftarrow \pi_h^{\mathrm{exp}, k}$ for all $h \in [H]$. \label{line:set-exp}
    \ELSE
      \STATE Set $\pi_h^k \leftarrow \pi_h^{\mathrm{cce}, k}$ for all $h \in [H]$. \label{line:set-cce}
    \ENDIF
    \FOR{stage $h = 1, 2, \dots, H$}
      \STATE Sample $(a_h^k, b_h^k) \sim \pi_h^k(\cdot \mid s_h^k)$ and set $\bphi_h^k \leftarrow \bphi(s_h^k, a_h^k, b_h^k)$.
      \algcomment{Variance weights (Section~\ref{sec:alg-variance-explore})}
      \STATE Compute $[\bar{\VV}_{k,h}\hat{V}_{k,h+1}](s_h^k, a_h^k, b_h^k)$ via \eqref{eq:emp-var}.
      \STATE Set $\sigma_{k,h} \leftarrow \sqrt{H + [\bar{\VV}_{k,h}\hat{V}_{k,h+1}](s_h^k, a_h^k, b_h^k) + 4 d^2 H U_{k,h}(s_h^k, a_h^k, b_h^k)}$ via \eqref{eq:sigma-def}.
      \STATE Update $\bSigma_{k+1, h} \leftarrow \bSigma_{k,h} + \sigma_{k,h}^{-2}\bphi_h^k (\bphi_h^k)^\top$ and observe $s_{h+1}^k \sim \PP_h(\cdot \mid s_h^k, a_h^k, b_h^k)$. \label{line:sigma-update}
    \ENDFOR
  \ENDFOR
\end{algorithmic}
\end{algorithm}

\subsection{Uncertainty Envelope}\label{sec:alg-envelope}

\paragraph{Weighted regression.}
At episode $k \in [K]$ and stage $h \in [H]$, \algname{} collects all previously observed transitions into the variance-weighted covariance matrix
\begin{align}\label{eq:cov-def}
  \bSigma_{k,h} \coloneqq H^{-2}\Ib_d + \sum_{i=1}^{k-1} \sigma_{i,h}^{-2}\bphi_h^i (\bphi_h^i)^\top,
\end{align}
where the variance weights $\sigma_{i,h} \ge \sqrt{H}$ are fixed when episode $i$ visits stage $h$ (Section~\ref{sec:alg-variance-explore}). At each update episode $k$ and stage $h = H, \dots, 1$, starting from $W_{k,H+1} = \hat{V}_{k,H+1} = \check{V}_{k,H+1} \equiv 0$, the learner solves four ridge regressions with respect to $\bSigma_{k,h}$:
\begin{align}
  \hat{\ub}_{k,h} &\coloneqq \bSigma_{k,h}^{-1}\sum_{i=1}^{k-1} \sigma_{i,h}^{-2}\bphi_h^i W_{k,h+1}(s_{h+1}^i), &
  \tilde{\wb}_{k,h} &\coloneqq \bSigma_{k,h}^{-1}\sum_{i=1}^{k-1} \sigma_{i,h}^{-2}\bphi_h^i \hat{V}_{k,h+1}^2(s_{h+1}^i), \label{eq:u-wtilde-def}\\
  \hat{\wb}_{k,h} &\coloneqq \bSigma_{k,h}^{-1}\sum_{i=1}^{k-1} \sigma_{i,h}^{-2}\bphi_h^i \hat{V}_{k,h+1}(s_{h+1}^i), &
  \check{\wb}_{k,h} &\coloneqq \bSigma_{k,h}^{-1}\sum_{i=1}^{k-1} \sigma_{i,h}^{-2}\bphi_h^i \check{V}_{k,h+1}(s_{h+1}^i). \label{eq:w-hat-check-def}
\end{align}
Here $\hat{\ub}_{k,h}$, $\hat{\wb}_{k,h}$, $\check{\wb}_{k,h}$, and $\tilde{\wb}_{k,h}$ are ridge estimators for $\wb_h(W_{k,h+1})$, $\wb_h(\hat{V}_{k,h+1})$, $\wb_h(\check{V}_{k,h+1})$, and $\wb_h(\hat{V}_{k,h+1}^2)$, respectively, with $\tilde{\wb}_{k,h}$ used for variance estimation. In each sum, a past transition $(s_h^i, a_h^i, b_h^i, s_{h+1}^i)$ from episode $i < k$ enters through
\begin{align*}
  \underbrace{\sigma_{i,h}^{-2}\bphi_h^i}_{\text{fixed in episode } i}
  \cdot
  \underbrace{\Big(W_{k,h+1}(s_{h+1}^i),\; \hat{V}_{k,h+1}^2(s_{h+1}^i),\; \hat{V}_{k,h+1}(s_{h+1}^i),\; \check{V}_{k,h+1}(s_{h+1}^i)\Big)}_{\text{recomputed at update episode } k},
\end{align*}
so the single weight $\sigma_{i,h}$ frozen at episode~$i$ must control the conditional variance of all four targets across every later update episode $k > i$.

\paragraph{Equilibrium backup.}
Because the CCE mapping is discontinuous in the payoff matrices, standard $\ell_\infty$-covering of continuous value classes does not directly control the induced equilibrium values. Following \citet{xie2020learning}, at each update episode $k$ and stage $h$, \algname{} discretizes $\hat{\ub}_{k,h}, \hat{\wb}_{k,h}, \check{\wb}_{k,h}$, and $\bSigma_{k,h}^{-1}$ onto a deterministic parameter grid (Section~\ref{sec:alg-details}) to obtain $\ub_{k,h}^+, \wb_{k,h}^+, \wb_{k,h}^-$, and $\tilde{\bSigma}_{k,h}^{-1}$, while retaining the unrounded estimators $\hat{\wb}_{\bar{k}, h}$ and $\tilde{\wb}_{\bar{k}, h}$ across episodes $k \ge \bar{k}$ for variance estimation.

Writing $\bphi = \bphi(s, a, b)$, at each update episode $k$ we define
\begin{align}
  U_{k,h}(s, a, b) &\coloneqq \Big[\big(\dotp{\ub_{k,h}^+}{\bphi}\big)_+ + 5\beta\sqrt{\big(\bphi^\top \tilde{\bSigma}_{k,h}^{-1}\bphi\big)_+} + \frac{5}{2}\varepsilon_0\Big]_{[0, H]}, \label{eq:U-round-def}\\
  \tilde{Q}_{k,h}^+(s, a, b) &\coloneqq \Big[r_h(s, a, b) + \dotp{\wb_{k,h}^+}{\bphi} + \beta\sqrt{\big(\bphi^\top \tilde{\bSigma}_{k,h}^{-1}\bphi\big)_+} + \frac{\varepsilon_0}{2}\Big]_{[0, H]}, \label{eq:Qplus-round-def}\\
  \tilde{Q}_{k,h}^-(s, a, b) &\coloneqq \Big[r_h(s, a, b) + \dotp{\wb_{k,h}^-}{\bphi} - \beta\sqrt{\big(\bphi^\top \tilde{\bSigma}_{k,h}^{-1}\bphi\big)_+} - \frac{\varepsilon_0}{2}\Big]_{[0, H]}, \label{eq:Qminus-round-def}
\end{align}
where the outward shifts by $\varepsilon_0 / 2$ and $5\varepsilon_0 / 2$ compensate for parameter-space rounding so that $\tilde{Q}_{k,h}^+$ and $U_{k,h}$ remain valid upper bounds and $\tilde{Q}_{k,h}^-$ remains a valid lower bound (Lemma~\ref{lem:rounding}). Since the learner controls both players in self-play, it can upper-bound the uncertainty of any future equilibrium at state $s$ by maximizing $U_{k,h}(s, \cdot, \cdot)$ over all joint actions:
\begin{align}\label{eq:W-def}
  W_{k,h}(s) \coloneqq \max_{(a, b) \in \cA \times \cB} U_{k,h}(s, a, b), \qquad
  \pi_h^{\mathrm{exp}, k}(s) \coloneqq \min\argmax_{(a, b) \in \cA \times \cB} U_{k,h}(s, a, b),
\end{align}
where $\min\argmax$ selects the lexicographically first maximizer. We call $W_{k,h}$ the \emph{uncertainty envelope}, and use the greedy joint policy $\pi^{\mathrm{exp}, k}$ during exploration episodes. For normal play, \algname{} invokes $\findcce\big(\tilde{Q}_{k,h}^+(s, \cdot, \cdot), \tilde{Q}_{k,h}^-(s, \cdot, \cdot)\big)$ (Algorithm~\ref{alg:find-cce} in Appendix~\ref{app:find-cce}) to compute the minimum-$\ell_2$-norm coarse correlated equilibrium $\pi_h^{\mathrm{cce}, k}(\cdot \mid s)$ together with its optimistic and pessimistic values $\hat{V}_{k,h}(s) = \DD_{\pi_h^{\mathrm{cce}, k}(s)}[\tilde{Q}_{k,h}^+(s)]$ and $\check{V}_{k,h}(s) = \DD_{\pi_h^{\mathrm{cce}, k}(s)}[\tilde{Q}_{k,h}^-(s)]$.

\paragraph{Control of future value gaps.}
Unlike $\hat{V}_{i,h}(s) - \check{V}_{i,h}(s)$, which only reflects the actions chosen by episode $i$'s equilibrium, the frozen envelope $W_{i,h}(s)$ upper-bounds the value gap in every later episode $j \ge i$: $0 \le \hat{V}_{j,h}(s) - \check{V}_{j,h}(s) \le W_{i,h}(s)$ (Lemma~\ref{lem:two-ep}). Specifically, whenever the ridge estimators $\hat{\ub}_{\bar{k},h}$, $\hat{\wb}_{\bar{k},h}$, and $\check{\wb}_{\bar{k},h}$ concentrate within a radius of $\beta$ in $\norm{\cdot}_{\bSigma_{\bar{k}, h}}$ (which holds simultaneously across all episodes and stages with high probability by Lemma~\ref{lem:reg-good}), assuming $\hat{V}_{j,h+1} - \check{V}_{j,h+1} \le W_{i,h+1}$, every $s \in \cS$ satisfies
\begin{align*}
  \hat{V}_{j,h}(s) - \check{V}_{j,h}(s)
  &\le \max_{(a, b) \in \cA \times \cB} \big(\tilde{Q}_{j,h}^+ - \tilde{Q}_{j,h}^-\big)(s, a, b) \\
  &\le \max_{(a, b) \in \cA \times \cB} \min\Big\{H,\, [\PP_h W_{i,h+1}](s, a, b) + 4\beta\norm{\bphi(s, a, b)}_{\bSigma_{\bar{j}, h}^{-1}} + 2\varepsilon_0\Big\}
   \le W_{i,h}(s),
\end{align*}
where the first inequality bounds $\DD_{\pi_h^{\mathrm{cce}, j}(s)}[\tilde{Q}_{j,h}^+(s) - \tilde{Q}_{j,h}^-(s)]$ by the maximum over all joint actions, the second substitutes the stage-$h$ confidence width at episode~$j$ together with $\hat{V}_{j,h+1} - \check{V}_{j,h+1} \le W_{i,h+1}$, and the third uses $\bSigma_{\bar{i}, h} \preceq \bSigma_{\bar{j}, h}$ and the bonus $5\beta = \beta + 4\beta$ in \eqref{eq:U-round-def}, which absorbs the $\beta$ regression error of $\hat{\ub}_{\bar{i}, h}$ while dominating the $4\beta$ width of $\tilde{Q}_{j,h}^+ - \tilde{Q}_{j,h}^-$. The same coefficient $5\beta$ yields $W_{j,h}(s) \le 2 W_{i,h}(s)$ for all $j \ge i$ (Lemma~\ref{lem:two-ep}): $U_{i,h}$ retains bonus $(5 - 1)\beta = 4\beta$ below while $U_{j,h}$ has bonus at most $(5 + 1)\beta = 6\beta \le 2 \cdot 4\beta$ above, propagating the factor~$2$ from stage $h + 1$ to stage~$h$.

\subsection{Variance Weights and Exploration}\label{sec:alg-variance-explore}

\paragraph{Variance weights.}
At stage $h$ of episode $k$, after sampling $(a_h^k, b_h^k) \sim \pi_h^k(\cdot \mid s_h^k)$ and setting $\bphi_h^k = \bphi(s_h^k, a_h^k, b_h^k)$, \algname{} forms the clipped empirical variance estimator and variance weight
\begin{align}
  [\bar{\VV}_{k,h}\hat{V}_{k,h+1}](s_h^k, a_h^k, b_h^k)
  &\coloneqq \Big[\big[\dotp{\tilde{\wb}_{\bar{k}, h}}{\bphi_h^k}\big]_{[0, H^2]} - \big[\dotp{\hat{\wb}_{\bar{k}, h}}{\bphi_h^k}\big]_{[0, H]}^2\Big]_{[0, H^2]}, \label{eq:emp-var}\\
  \sigma_{k,h}
  &\coloneqq \sqrt{H + [\bar{\VV}_{k,h}\hat{V}_{k,h+1}](s_h^k, a_h^k, b_h^k) + 4 d^2 H U_{k,h}(s_h^k, a_h^k, b_h^k)}. \label{eq:sigma-def}
\end{align}
The term $4 d^2 H U_{k,h}(s_h^k, a_h^k, b_h^k)$ in \eqref{eq:sigma-def} plays two roles in the concentration analysis. First, because $(\dotp{\ub_{k,h}^+}{\bphi})_+ \ge 0$ in \eqref{eq:U-round-def}, $U_{k,h}(s, a, b) \ge \min\{H,\, 5\beta\norm{\bphi}_{\bSigma_{\bar{k}, h}^{-1}} + 2\varepsilon_0\} \ge \norm{\bphi}_{\bSigma_{k,h}^{-1}}$ holds deterministically (Lemma~\ref{lem:rounding}), so $\sigma_{k,h}^2 \ge 4 d^2 H \norm{\bphi_h^k}_{\bSigma_{k,h}^{-1}}$ bounds the leverage of $\sigma_{k,h}^{-1}\bphi_h^k$ in Bernstein's inequality (Lemmas~\ref{lem:leverage} and~\ref{lem:new-conc}). Second, in the backward-in-$h$, forward-in-$k$ induction (Lemma~\ref{lem:reg-good}), for each earlier episode $i < k$, the floor on $U_{i,h}$ absorbs the variance estimation error of $[\bar{\VV}_{i,h}\hat{V}_{i,h+1}]$ into $H U_{i,h}$ (Lemma~\ref{lem:var-sandwich}), while stage-$(h+1)$ confidence for $j \ge i$ gives
\begin{align*}
  \big[\VV_h(\hat{V}_{j,h+1} - V_{h+1}^*)\big](s_h^i, a_h^i, b_h^i)
  \le H[\PP_h W_{i,h+1}](s_h^i, a_h^i, b_h^i)
  \le H U_{i,h}(s_h^i, a_h^i, b_h^i)
  \le \frac{\sigma_{i,h}^2}{4 d^2},
\end{align*}
and analogously $[\VV_h W_{j,h+1}](s_h^i, a_h^i, b_h^i) \le 2 H U_{i,h}(s_h^i, a_h^i, b_h^i) \le \sigma_{i,h}^2 / d^2$. Thus \eqref{eq:sigma-def} fulfills \eqref{eq:future-var-req} simultaneously for the value residuals and the envelope targets, attaining confidence radius $\beta = \tilde{O}(\sqrt{d})$.

\paragraph{Initial-state exploration.}
Because $W_{k,h}$ maximizes $U_{k,h}$ over all joint actions, executing $\pi^{\mathrm{cce}, k}$ alone need not shrink $U_{k,h}$, and large values of $U_{k,h}$ would inflate $\sum_{h=1}^H \sigma_{k,h}^2$ from $O(H^2)$ to $O(d^2 H^3)$; meanwhile, switching from $\pi^{\mathrm{cce}, k}$ to exploration mid-episode would alter the executed marginals $(\mu^k, \nu^k)$ and break \eqref{eq:coupled-br}. Instead, when the episode-$k$ regression confidence bounds hold (which depend only on transitions from episodes $1, \dots, k - 1$ and hold with high probability by Lemma~\ref{lem:reg-good}), \eqref{eq:U-round-def}--\eqref{eq:W-def} ensure $[\PP_h W_{k,h+1}](s, a, b) \le U_{k,h}(s, a, b) \le W_{k,h}(s)$ for all $(s, a, b, h)$ (Lemma~\ref{lem:single-ep}). With $\{U_{k,h}, W_{k,h}\}_{h=1}^{H}$ fixed prior to episode~$k$, $\{W_{k,h}(s_h^k)\}_{h=1}^{H+1}$ is therefore a supermartingale along the episode-$k$ trajectory under any executed policy $\pi^k$, satisfying $\EE_{\pi^k}[U_{k,h}(s_h^k, a_h^k, b_h^k) \mid s_1^k] \le \EE_{\pi^k}[W_{k,h}(s_h^k) \mid s_1^k] \le W_{k,1}(s_1^k)$ for all $h \in [H]$. Testing $W_{k,1}(s_1^k)$ once before stage~$1$ thus partitions $[K]$ into exploration episodes $\cK_{\mathrm{exp}} \coloneqq \{k \in [K] : W_{k,1}(s_1^k) > \varepsilon_1\}$ ($\varepsilon_1 = d^{-2}$) and normal episodes $[K] \setminus \cK_{\mathrm{exp}}$:
\begin{itemize}[leftmargin=*]
  \item \emph{Normal episodes} ($W_{k,1}(s_1^k) \le \varepsilon_1$). The learner commits to $\pi^{\mathrm{cce}, k}$ across all $H$ stages, and the supermartingale property caps the expected envelope variance overhead by
  \begin{align*}
    4 d^2 H \sum_{h=1}^H \EE_{\pi^k}\big[U_{k,h}(s_h^k, a_h^k, b_h^k) \bigm| s_1^k\big]
    \le 4 d^2 H^2 W_{k,1}(s_1^k)
    \le 4 H^2,
  \end{align*}
  matching the $O(H^2)$ Bellman total variance of the executed policy value $V_{h+1}^{\pi^k}$ (Lemma~\ref{lem:within-var}) and yielding the leading $\tilde{O}(d\sqrt{H^3 K})$ regret rate.
  \item \emph{Exploration episodes} ($W_{k,1}(s_1^k) > \varepsilon_1$). The learner commits to $\pi^{\mathrm{exp}, k}$ across all $H$ stages, achieving $W_{k,h}(s_h^k) = U_{k,h}(s_h^k, a_h^k, b_h^k)$ at every visited state so that $W_{k,1}(s_1^k)$ telescopes directly into the variance-weighted rollout bonuses (Lemma~\ref{lem:within-unroll}). By Lemma~\ref{lem:within-var}, $\EE_{\pi^k}[\sum_{h=1}^H \sigma_{k,h}^2 \mid s_1^k]$ is at most $6 d^2 H^3 W_{k,1}(s_1^k)$ on exploration episodes. This linear dependence on $W_{k,1}(s_1^k)$, together with the elliptical potential bound (Lemma~\ref{lem:across-ep}), yields the self-bounding inequality
  \begin{align*}
    \sum_{k \in \cK_{\mathrm{exp}}} W_{k,1}(s_1^k)
    \le \tilde{O}\big(d\sqrt{H}\big)\bigg(d^2 H^3 \sum_{k \in \cK_{\mathrm{exp}}} W_{k,1}(s_1^k)\bigg)^{1/2},
  \end{align*}
  which implies $\sum_{k \in \cK_{\mathrm{exp}}} W_{k,1}(s_1^k) = \tilde{O}(d^4 H^4)$ and bounds the exploration regret by $H|\cK_{\mathrm{exp}}| \le d^2 H \sum_{k \in \cK_{\mathrm{exp}}} W_{k,1}(s_1^k) = \tilde{O}(d^6 H^5)$.
\end{itemize}
The envelope recursion \eqref{eq:U-round-def}--\eqref{eq:W-def} is analogous to bonus-driven value iteration in reward-free exploration \citep{wang2020reward}, triggered online whenever $W_{k,1}(s_1^k) > d^{-2}$.

\subsection{Implementation Details}\label{sec:alg-details}

\paragraph{Rare switching.}
Following \citet{abbasi2011improved} and \citet{he2023nearly}, Algorithm~\ref{alg:main} recomputes the regression coefficients, rounded parameters, and backup policies only at $k = 1$ and whenever $\det(\bSigma_{k,h'}) \ge 2\det(\bSigma_{k_{\mathrm{last}}, h'})$ for some stage $h' \in [H]$ (Line~\ref{line:det-switch}). Because $\norm{\sigma_{i,h}^{-1}\bphi_h^i}_2 \le H^{-1/2}$, determinant doubling occurs at most $O(d H \iota)$ times across all $K$ episodes, while $\norm{\bphi}_{\bSigma_{\bar{k}, h}^{-1}} \le \sqrt{2}\norm{\bphi}_{\bSigma_{k,h}^{-1}}$ holds at every intermediate episode $k \ge \bar{k}$ (Lemma~\ref{lem:leverage}).

\paragraph{Outward rounding.}
To avoid covering discontinuous CCE policies over continuous matrix balls, Line~\ref{line:round} rounds $\hat{\ub}_{k,h}, \hat{\wb}_{k,h}, \check{\wb}_{k,h}$ coordinate-wise onto a scalar grid of step size $\delta_{\mathrm{v}} = \varepsilon_0 / (2\sqrt{d})$ over $[-H^{3/2}\sqrt{dK}, H^{3/2}\sqrt{dK}]$ and rounds the upper-triangular entries of $\bSigma_{k,h}^{-1}$ onto a scalar grid of step size $\delta_{\mathrm{m}} = \varepsilon_0^2 / (200 d \beta^2)$ over $[-H^2, H^2]$ via \eqref{eq:scalar-round} in Appendix~\ref{app:find-cce-round}. Combined with the unique minimum-$\ell_2$-norm CCE selection in \findcce{} (Algorithm~\ref{alg:find-cce}), this restricts $(W_{k,h}, \hat{V}_{k,h}, \check{V}_{k,h})$ to a deterministic finite class $\cG_h$ of log-cardinality $\ln|\cG_h| = \tilde{O}(d^2)$ (Lemma~\ref{lem:grid-card}) while perturbing the unrounded confidence scores outward by at most $\varepsilon_0$ (Lemma~\ref{lem:rounding}).

\paragraph{Computational efficiency.}
The triples $(W_{k,h}, \hat{V}_{k,h}, \check{V}_{k,h})$ are evaluated lazily only at the states queried by the algorithm: at update episode $k$, the stage-$h$ regressions \eqref{eq:u-wtilde-def}--\eqref{eq:w-hat-check-def} query $W_{k,h+1}$, $\hat{V}_{k,h+1}$, and $\check{V}_{k,h+1}$ at the $k - 1$ historical next states $\{s_{h+1}^i\}_{i=1}^{k-1}$ (which vanish at $h = H$), and trajectory execution queries $(W_{k,h}, \hat{V}_{k,h}, \check{V}_{k,h})$ along $\{s_h^k\}_{h=1}^H$. The runtime is therefore independent of $|\cS|$. Across all $K$ episodes, \algname{} makes $O(d H^2 K \iota)$ oracle calls to the $|\cA||\cB|$-variable convex quadratic program \eqref{eq:qp-cce} and performs $O(d^3 |\cA||\cB| H^2 K \iota)$ additional real-arithmetic operations (Appendix~\ref{app:complexity}).

\section{Main Results}\label{sec:main-results}

We now establish our main theoretical guarantees: the high-probability regret bound of \algname{} (Theorem~\ref{thm:main}) and its PAC sample complexity for learning approximate Nash equilibria (Corollary~\ref{cor:pac}). Recall for any $\delta \in (0, 1)$ the logarithmic factors $\iota = \max\{1, \ln(1 + H^2 K / d)\}$ and $\iota_\delta = \ln(e d H K / \delta)$.

\begin{theorem}\label{thm:main}
Suppose Assumption~\ref{ass:linear-mg} holds. For any $\delta \in (0, 1)$, under the hyperparameter choices in \eqref{eq:param-choices}, with probability at least $1 - \delta$, the regret of \algname{} (Algorithm~\ref{alg:main}) satisfies
\begin{align}\label{eq:main-regret}
  \Regret(K) = O\Big(d\sqrt{H^3 K \iota \iota_\delta^2} + d^6 H^5 \iota \iota_\delta^2\Big) = \tilde{O}\Big(d\sqrt{H^3 K} + d^6 H^5\Big).
\end{align}
\end{theorem}

Compared with \texttt{OMNI-VI} \citep{xie2020learning}, which achieves $\tilde{O}(d^{3/2} H^2 \sqrt{K})$ regret (with unknown linear rewards), Theorem~\ref{thm:main} saves a factor of $\sqrt{d H}$ in the leading $\sqrt{K}$ term while remaining computationally efficient, and setting $\delta = 1 / (H K)$ (with $\Regret(K) \le H K$ on the failure event) yields the same $\tilde{O}(d\sqrt{H^3 K} + d^6 H^5)$ bound in expectation. Moreover, when $|\cB| = 1$, a Linear Markov Game reduces to a single-agent Linear MDP with $V_1^{\dagger, \nu^k}(s_1^k) - V_1^{\mu^k, \dagger}(s_1^k) = V_1^*(s_1^k) - V_1^{\mu^k}(s_1^k)$, so for $d \ge 5$, $H \ge 3$, and $K \gtrsim d^2 H$, the $\Omega(d\sqrt{H^3 K})$ lower bound of \citet{zhou2021nearly} (see also \citealt{he2023nearly}) carries over directly, showing that Theorem~\ref{thm:main} is minimax optimal up to logarithmic factors once $K \gtrsim d^{10} H^7$.

To extract a single Markov policy pair $(\bar{\mu}, \bar{\nu})$ after running \algname{} for $K$ episodes, at each $(s, h) \in \cS \times [H]$ we select the historical CCE marginals with the tightest pessimistic and optimistic value certificates:
\begin{align}
  i_h(s) &\coloneqq \min\argmax_{k \in [K]} \check{V}_{k,h}(s), \qquad
  j_h(s) \coloneqq \min\argmin_{k \in [K]} \hat{V}_{k,h}(s), \notag\\
  \big(\bar{\mu}_h(\cdot \mid s),\, \bar{\nu}_h(\cdot \mid s)\big)
  &\coloneqq \big(\mu_h^{\mathrm{cce}, i_h(s)}(\cdot \mid s),\, \nu_h^{\mathrm{cce}, j_h(s)}(\cdot \mid s)\big). \label{eq:cert-policy}
\end{align}
Unlike online execution, post-training certification requires only the best-response inequalities \eqref{eq:coupled-br} without a shared trajectory for \eqref{eq:coupled-unroll}, so $i_h(s)$ and $j_h(s)$ may come from different episodes. Because $(\pi_h^{\mathrm{cce}, k}, \hat{V}_{k,h}, \check{V}_{k,h})$ changes only in update episodes, evaluating \eqref{eq:cert-policy} lazily at any $(s, h)$ requires storing only the $O(d H \iota)$ update-episode parameter tuples and makes at most $O(d H \iota)$ calls to \findcce{}.

\begin{corollary}[PAC Sample Complexity for Approximate Nash Equilibrium]\label{cor:pac}
Suppose the hypotheses and hyperparameter choices of Theorem~\ref{thm:main} hold and $s_1^k \overset{\mathrm{i.i.d.}}{\sim} \rho$ for an unknown initial-state distribution $\rho$ over $\cS$ (including a deterministic start $s_1^k \equiv s_1$ as a point mass). Then with probability at least $1 - \delta$, the Markov policy pair $(\bar{\mu}, \bar{\nu})$ defined in \eqref{eq:cert-policy} satisfies
\begin{align}\label{eq:pac-bound}
  \EE_{s_1 \sim \rho}\Big[V_1^{\dagger, \bar{\nu}}(s_1) - V_1^{\bar{\mu}, \dagger}(s_1)\Big]
  = O\bigg(d\sqrt{\frac{H^3 \iota \iota_\delta^2}{K}} + \frac{d^4 H^4 \iota \iota_\delta^2}{K}\bigg)
  = \tilde{O}\bigg(d\sqrt{\frac{H^3}{K}} + \frac{d^4 H^4}{K}\bigg).
\end{align}
Consequently, for any $\epsilon \in (0, H]$, $K = \tilde{O}(d^2 H^3 / \epsilon^2 + d^4 H^4 / \epsilon)$ episodes suffice to output a Markov $\epsilon$-approximate Nash equilibrium pair with probability at least $1 - \delta$.
\end{corollary}

Compared with \texttt{OMNI-VI}'s $\tilde{O}(d^3 H^4 / \epsilon^2)$ sample complexity \citep{xie2020learning}, Corollary~\ref{cor:pac} saves a factor of $d H$ in the leading $1/\epsilon^2$ term and outputs a single Markov policy pair, extending the fixed-start single-episode selection of \citet{xie2020learning} to statewise selection under general initial-state distributions $\rho$ (cf.\ statewise mixture policies in \citealt{jin2022v}). Moreover, by Lemma~\ref{lem:two-ep}, even on exploration episodes the CCE candidate satisfies
\begin{align*}
  \hat{V}_{k,1}(s_1^k) - \check{V}_{k,1}(s_1^k) \le W_{k,1}(s_1^k).
\end{align*}
Consequently, summing $\hat{V}_{k,1}(s_1^k) - \check{V}_{k,1}(s_1^k)$ over $k \in \cK_{\mathrm{exp}}$ incurs $\sum_{k \in \cK_{\mathrm{exp}}} W_{k,1}(s_1^k) = \tilde{O}(d^4 H^4)$ directly, whereas online regret pays up to $H$ on each of the $|\cK_{\mathrm{exp}}| = \tilde{O}(d^6 H^4)$ exploration episodes, improving the lower-order PAC term from $d^6 H^5 / \epsilon$ to $d^4 H^4 / \epsilon$.

The proofs of Theorem~\ref{thm:main} and Corollary~\ref{cor:pac} are deferred to Appendix~\ref{section:proof_main}.

\section{Conclusion}\label{sec:conclusion}

We introduced \algname{}, a computationally efficient reinforcement learning algorithm for episodic two-player zero-sum Linear Markov Games. By constructing a joint-action uncertainty envelope on the variance-weighted covariance matrix so that frozen variance weights continue to control future residual variances across equilibrium jumps, and pairing it with episode-level initial-state exploration, \algname{} achieves $\tilde{O}(d\sqrt{H^3 K} + d^6 H^5)$ duality-gap regret, matching the $\Omega(d\sqrt{H^3 K})$ minimax lower bound up to logarithmic factors for $K \gtrsim d^{10} H^7$. Two natural directions remain open for future work: establishing instance-dependent guarantees such as first-order and variance-dependent regret bounds for Linear Markov Games, in the spirit of recent advances for single-agent Linear MDPs \citep{wagenmaker2022first,zhao2026efficient}; and designing decentralized no-regret dynamics for Linear Markov Games that avoid solving joint-action matrix games of size $|\cA| \times |\cB|$ while preserving minimax optimal $d$ and $H$ dependence.

\section*{Acknowledgment}

We thank Zixiang Chen, Jiafan He, and Weitong Zhang for insightful discussions at an early stage of this work. We used Gemini 4 Argon in the ideation stage of this work. It proposed the idea of the uncertainty envelope, and helped us substantiate our intuition about why the variance-weighted approach for Linear MDPs fails in Markov games. We used Claude Opus 5.6 and GPT 6.3 Astra to further streamline and check the proofs, search for related work, and improve the presentation.

\newpage
\appendix

\section{Additional Preliminaries}\label{app:prelim}

This section collects the Bellman equations, an equivalent form of the duality-gap regret, and a comparison between Linear Markov Games and Linear Mixture Markov Games, which are deferred from Section~\ref{sec:setting}.

\subsection{Bellman Equations}\label{app:prelim-bellman}

For any Markov joint policy $\pi$, the value function satisfies $V_{H+1}^\pi \equiv 0$ and
\begin{align*}
  V_h^\pi(s) = \DD_{\pi_h(\cdot \mid s)}\big[r_h(s, \cdot, \cdot) + [\PP_h V_{h+1}^\pi](s, \cdot, \cdot)\big].
\end{align*}
For any Markov policies $\mu$ of Player~1 and $\nu$ of Player~2, the best-response and Nash equilibrium values satisfy $V_{H+1}^{\dagger, \nu} = V_{H+1}^{\mu, \dagger} = V_{H+1}^* \equiv 0$ and
\begin{align}
  Q_h^{\dagger, \nu}(s, a, b) &= r_h(s, a, b) + [\PP_h V_{h+1}^{\dagger, \nu}](s, a, b), &
  V_h^{\dagger, \nu}(s) &= \max_{a \in \cA} \sum_{b \in \cB} \nu_h(b \mid s)\, Q_h^{\dagger, \nu}(s, a, b), \label{eq:bellman-br1}\\
  Q_h^{\mu, \dagger}(s, a, b) &= r_h(s, a, b) + [\PP_h V_{h+1}^{\mu, \dagger}](s, a, b), &
  V_h^{\mu, \dagger}(s) &= \min_{b \in \cB} \sum_{a \in \cA} \mu_h(a \mid s)\, Q_h^{\mu, \dagger}(s, a, b), \label{eq:bellman-br2}\\
  Q_h^*(s, a, b) &= r_h(s, a, b) + [\PP_h V_{h+1}^*](s, a, b), &
  V_h^*(s) &= \val\big(Q_h^*(s, \cdot, \cdot)\big). \label{eq:bellman-nash}
\end{align}

\subsection{Interpretation of the Duality-Gap Regret}\label{app:prelim-regret}

Each summand of the regret \eqref{eq:def-regret} decomposes around the Nash value as
\begin{align*}
  V_1^{\dagger, \nu^k}(s_1^k) - V_1^{\mu^k, \dagger}(s_1^k)
  = \Big(V_1^{\dagger, \nu^k}(s_1^k) - V_1^*(s_1^k)\Big) + \Big(V_1^*(s_1^k) - V_1^{\mu^k, \dagger}(s_1^k)\Big),
\end{align*}
where both terms are nonnegative and measure the exploitability of $\nu^k$ and $\mu^k$, respectively; thus their sum vanishes if and only if $(\mu^k, \nu^k)$ forms a Nash equilibrium from $s_1^k$.

\subsection{Comparison with Linear Mixture Markov Games}\label{app:prelim-mixture}

At a fixed feature dimension $d$, Linear Markov Games and Linear Mixture Markov Games \citep{chen2022almost} are structurally distinct and generally incomparable. In Linear Mixture Markov Games, the learner observes the basis transition kernel $\bphi(s' \mid s, a, b)$ and forms the $d$-dimensional state-integrated feature $\bphi_V(s, a, b) = \sum_{s'} \bphi(s' \mid s, a, b) V(s')$, reducing transition estimation at stage $h$ to linear regression for a single fixed target $\btheta_h^* \in \RR^d$. Under Assumption~\ref{ass:linear-mg}, only the state-action feature $\bphi(s, a, b) \in \RR^d$ is available and $\btheta_h(\cdot)$ is an arbitrary vector of signed measures over $\cS$; hence $[\PP_h V](s, a, b)$ can only be estimated by regressing realized values $V(s_{h+1}^i)$ onto $\bphi_h^i$, coupling the regression noise with any randomness in $V$.

\section{Proof of Main Results}\label{section:proof_main}

Throughout the appendices, for any failure probability $\delta \in (0, 1)$, recall $\iota = \max\{1, \ln(1 + H^2 K / d)\}$ and $\iota_\delta = \ln(e d H K / \delta) > 1$ (noting $\iota \le 2\iota_\delta$), and instantiate Algorithm~\ref{alg:main} with the deterministic hyperparameters
\begin{align}\label{eq:param-choices}
  \varepsilon_1 = \frac{1}{d^2}, \qquad
  \varepsilon_0 = \frac{1}{16 d^3 H^3 K}, \qquad
  \beta = \sqrt{d} + 3000\big(\sqrt{d\iota\iota_\delta} + \iota_\delta\big).
\end{align}

\subsection{Proof of Theorem~\ref{thm:main}}\label{app:proof-thm-main}

We first introduce the interaction filtrations and the two high-probability events governing regression accuracy and across-episode potential transfer. For each $k \in [K]$ and $h \in [H]$, let $\cF_{k,h}^-$ denote the $\sigma$-field generated by all random variables up to and including $s_h^k$ (prior to drawing $(a_h^k, b_h^k)$), let $\cF_{k,h}$ denote the $\sigma$-field generated by $\cF_{k,h}^-$ together with $(a_h^k, b_h^k)$ (prior to drawing $s_{h+1}^k$), and let $\cF_k$ denote the $\sigma$-field generated by all random variables through the end of episode $k$ (prior to observing $s_1^{k+1}$, with $\cF_0$ trivial and $\cF_{K+1, 1}^- \coloneqq \cF_K$). Set $\xb_{i,h} \coloneqq \sigma_{i,h}^{-1}\bphi_h^i$ for all $(i, h) \in [K] \times [H]$, and recall that $\bar{k} \le k$ denotes the value of $k_{\mathrm{last}}$ during episode $k$ and $\cK_{\mathrm{exp}} = \{k \in [K] : W_{k,1}(s_1^k) > \varepsilon_1\}$.

For each $(k, h) \in [K] \times [H]$, define the $\cF_{k,1}^-$-measurable regression-confidence event
\begin{align}\label{eq:E-reg-def}
  \cE_{\mathrm{reg}, k, h} \coloneqq \Big\{
    &\norm{\hat{\ub}_{\bar{k}, h} - \wb_h(W_{k,h+1})}_{\bSigma_{\bar{k}, h}} \le \beta,\quad
     \norm{\hat{\wb}_{\bar{k}, h} - \wb_h(\hat{V}_{k,h+1})}_{\bSigma_{\bar{k}, h}} \le \beta, \notag\\
    &\norm{\check{\wb}_{\bar{k}, h} - \wb_h(\check{V}_{k,h+1})}_{\bSigma_{\bar{k}, h}} \le \beta,\quad
     \norm{\tilde{\wb}_{\bar{k}, h} - \wb_h(\hat{V}_{k,h+1}^2)}_{\bSigma_{\bar{k}, h}} \le 2 H \beta
  \Big\},
\end{align}
and put $\cE_{\mathrm{reg}, k} \coloneqq \bigcap_{h=1}^H \cE_{\mathrm{reg}, k, h} \in \cF_{k,1}^-$ for $k \in [K]$ and $\cE_{\mathrm{reg}} \coloneqq \bigcap_{k=1}^K \cE_{\mathrm{reg}, k}$. In addition, for each $(k, h) \in [K] \times [H]$, define the clipped rollout bonus and the episode bonus potential
\begin{align}\label{eq:Bkh-Yk-def}
  B_{k,h} \coloneqq \min\Big\{H,\, 6\beta\norm{\bphi_h^k}_{\bSigma_{\bar{k}, h}^{-1}} + 3\varepsilon_0\Big\}, \qquad
  Y_k \coloneqq \sum_{h=1}^H \frac{B_{k,h}^2}{\sigma_{k,h}^2},
\end{align}
and define the potential-transfer event
\begin{align}\label{eq:E-pot-def}
  \cE_{\mathrm{pot}} \coloneqq \bigg\{\sum_{k=1}^K \EE\big[Y_k \bigm| \cF_{k,1}^-\big]
  \le 2\sum_{k=1}^K Y_k + \frac{4 H}{d^2}\ln(64/\delta)\bigg\}.
\end{align}

The proof of Theorem~\ref{thm:main} rests on four lemmas, whose proofs are given in Appendix~\ref{app:proof-lemmas}. The first lemma certifies simultaneous regression concentration across all episodes and stages.

\begin{lemma}[Simultaneous Regression Confidence]\label{lem:reg-good}
Under the hyperparameter choices in \eqref{eq:param-choices}, $\PP(\cE_{\mathrm{reg}}) \ge 1 - \delta / 32$.
\end{lemma}

The second and third lemmas operate conditionally on $\cF_{k,1}^-$ within a single episode $k \in [K]$: Lemma~\ref{lem:within-unroll} unrolls the duality-gap regret on normal episodes and the initial-state envelope on exploration episodes into the expected rollout bonuses, and Lemma~\ref{lem:within-var} bounds the conditional episode total variance under both regimes.

\begin{lemma}[Within-Episode Bonus Unrolling]\label{lem:within-unroll}
Fix any episode $k \in [K]$. On the $\cF_{k,1}^-$-measurable event $\cE_{\mathrm{reg}, k}$,
\begin{align}
  V_1^{\dagger, \nu^k}(s_1^k) - V_1^{\mu^k, \dagger}(s_1^k)
  \le \hat{V}_{k,1}(s_1^k) - \check{V}_{k,1}(s_1^k)
  &\le \EE\bigg[\sum_{h=1}^H B_{k,h} \;\Big|\; \cF_{k,1}^-\bigg] \qquad (k \notin \cK_{\mathrm{exp}}), \label{eq:unroll-normal}\\
  W_{k,1}(s_1^k)
  &\le \EE\bigg[\sum_{h=1}^H B_{k,h} \;\Big|\; \cF_{k,1}^-\bigg] \qquad (k \in \cK_{\mathrm{exp}}). \label{eq:unroll-exp}
\end{align}
\end{lemma}

\begin{lemma}[Conditional Episode Total Variance]\label{lem:within-var}
Fix any episode $k \in [K]$. On the $\cF_{k,1}^-$-measurable event $\cE_{\mathrm{reg}, k}$,
\begin{align}\label{eq:within-var}
  \EE\bigg[\sum_{h=1}^H \sigma_{k,h}^2 \;\Big|\; \cF_{k,1}^-\bigg]
  \le \begin{cases}
    9 H^2, & k \notin \cK_{\mathrm{exp}}, \\[3pt]
    6 d^2 H^3 W_{k,1}(s_1^k), & k \in \cK_{\mathrm{exp}}.
  \end{cases}
\end{align}
\end{lemma}

The fourth lemma converts the conditional bonus sums across any subset of episodes $\cK' \subseteq [K]$ into the corresponding conditional variance sums via the elliptical potential of $\bSigma_{k,h}$ and a multiplicative Freedman inequality.

\begin{lemma}[Across-Episode Bonus Potential Transfer]\label{lem:across-ep}
Under the hyperparameter choices in \eqref{eq:param-choices}, $\PP(\cE_{\mathrm{pot}}) \ge 1 - \delta / 32$, and on $\cE_{\mathrm{pot}}$, simultaneously for every subset $\cK' \subseteq [K]$,
\begin{align}\label{eq:cond-cs}
  \sum_{k \in \cK'} \EE\bigg[\sum_{h=1}^H B_{k,h} \;\Big|\; \cF_{k,1}^-\bigg]
  \le O\big(d\sqrt{H \iota}\,\iota_\delta\big) \bigg(\sum_{k \in \cK'} \EE\bigg[\sum_{h=1}^H \sigma_{k,h}^2 \;\Big|\; \cF_{k,1}^-\bigg]\bigg)^{1/2}.
\end{align}
\end{lemma}

\begin{proof}[Proof of Theorem~\ref{thm:main}]
By Lemmas~\ref{lem:reg-good} and~\ref{lem:across-ep}, $\PP(\cE_{\mathrm{reg}} \cap \cE_{\mathrm{pot}}) \ge 1 - \delta$. On $\cE_{\mathrm{reg}} \cap \cE_{\mathrm{pot}}$, we partition the cumulative regret \eqref{eq:def-regret} into normal and exploration episodes:
\begin{align}\label{eq:regret-split}
  \Regret(K)
  = \sum_{k \notin \cK_{\mathrm{exp}}} \Big(V_1^{\dagger, \nu^k}(s_1^k) - V_1^{\mu^k, \dagger}(s_1^k)\Big)
    + \sum_{k \in \cK_{\mathrm{exp}}} \Big(V_1^{\dagger, \nu^k}(s_1^k) - V_1^{\mu^k, \dagger}(s_1^k)\Big).
\end{align}
On normal episodes $\cK' = [K] \setminus \cK_{\mathrm{exp}}$,
\begin{align}
  \sum_{k \notin \cK_{\mathrm{exp}}} \Big(V_1^{\dagger, \nu^k}(s_1^k) - V_1^{\mu^k, \dagger}(s_1^k)\Big)
  &\le \sum_{k \notin \cK_{\mathrm{exp}}} \Big(\hat{V}_{k,1}(s_1^k) - \check{V}_{k,1}(s_1^k)\Big) \notag\\
  &\le \sum_{k \notin \cK_{\mathrm{exp}}} \EE\bigg[\sum_{h=1}^H B_{k,h} \;\Big|\; \cF_{k,1}^-\bigg]
   = O\Big(d\sqrt{H^3 K \iota \iota_\delta^2}\Big), \label{eq:normal-regret-final}
\end{align}
where the inequalities apply \eqref{eq:unroll-normal} and \eqref{eq:cond-cs} together with the first branch of \eqref{eq:within-var}. On exploration episodes $\cK' = \cK_{\mathrm{exp}}$,
\begin{align*}
  \sum_{k \in \cK_{\mathrm{exp}}} W_{k,1}(s_1^k)
  \le \sum_{k \in \cK_{\mathrm{exp}}} \EE\bigg[\sum_{h=1}^H B_{k,h} \;\Big|\; \cF_{k,1}^-\bigg]
  \le O\big(d\sqrt{H \iota}\,\iota_\delta\big)\bigg(6 d^2 H^3 \sum_{k \in \cK_{\mathrm{exp}}} W_{k,1}(s_1^k)\bigg)^{1/2},
\end{align*}
where the inequalities apply \eqref{eq:unroll-exp} and \eqref{eq:cond-cs} together with the second branch of \eqref{eq:within-var}. Solving this quadratic inequality yields
\begin{align}\label{eq:exp-W-sum}
  \sum_{k \in \cK_{\mathrm{exp}}} W_{k,1}(s_1^k) = O\Big(d^4 H^4 \iota \iota_\delta^2\Big),
\end{align}
and consequently
\begin{align}\label{eq:exp-regret-final}
  \sum_{k \in \cK_{\mathrm{exp}}} \Big(V_1^{\dagger, \nu^k}(s_1^k) - V_1^{\mu^k, \dagger}(s_1^k)\Big)
  \le H|\cK_{\mathrm{exp}}|
  \le d^2 H \sum_{k \in \cK_{\mathrm{exp}}} W_{k,1}(s_1^k)
  = O\Big(d^6 H^5 \iota \iota_\delta^2\Big),
\end{align}
where the second inequality uses $W_{k,1}(s_1^k) > \varepsilon_1 = d^{-2}$ for $k \in \cK_{\mathrm{exp}}$ and the equality substitutes \eqref{eq:exp-W-sum}. Substituting \eqref{eq:normal-regret-final} and \eqref{eq:exp-regret-final} into \eqref{eq:regret-split} establishes \eqref{eq:main-regret}.
\end{proof}

\subsection{Proof of Corollary~\ref{cor:pac}}\label{app:proof-cor-pac}

\begin{proof}[Proof of Corollary~\ref{cor:pac}]
The policy pair $(\bar{\mu}, \bar{\nu})$ in \eqref{eq:cert-policy} is measurable by Lemma~\ref{lem:find-cce}. On $\cE_{\mathrm{reg}}$, we first show by backward induction on $h = H + 1, H, \dots, 1$ that every $s \in \cS$ satisfies
\begin{align}\label{eq:cert-sandwich}
  \max_{k \in [K]} \check{V}_{k,h}(s)
  \le V_h^{\bar{\mu}, \dagger}(s)
  \le V_h^*(s)
  \le V_h^{\dagger, \bar{\nu}}(s)
  \le \min_{k \in [K]} \hat{V}_{k,h}(s).
\end{align}
At $h = H + 1$, all terms vanish. Fix $h \in [H]$, assume \eqref{eq:cert-sandwich} holds at stage $h + 1$, and fix $s \in \cS$ with $i = i_h(s)$ and $j = j_h(s)$. For all $(a, b) \in \cA \times \cB$, we have
\begin{alignat*}{3}
  \tilde{Q}_{i,h}^-(s, a, b)
  &\le \underline{Q}_{\bar{i}, h}(s, a, b)
  &&\le \big[r_h(s, a, b) + [\PP_h \check{V}_{i,h+1}](s, a, b)\big]_{[0, H]}
  &&\le Q_h^{\bar{\mu}, \dagger}(s, a, b), \\
  \tilde{Q}_{j,h}^+(s, a, b)
  &\ge \overline{Q}_{\bar{j}, h}(s, a, b)
  &&\ge \big[r_h(s, a, b) + [\PP_h \hat{V}_{j,h+1}](s, a, b)\big]_{[0, H]}
  &&\ge Q_h^{\dagger, \bar{\nu}}(s, a, b),
\end{alignat*}
where the first inequality in each row uses \eqref{eq:outward-Q}, the second uses \eqref{eq:Qbar-single}--\eqref{eq:Qunder-single} and $\cE_{\mathrm{reg}, i, h} \cap \cE_{\mathrm{reg}, j, h}$, and the third uses the stage-$(h + 1)$ induction hypothesis with $Q_h^{\bar{\mu}, \dagger}, Q_h^{\dagger, \bar{\nu}} \in [0, H]$. Consequently,
\begin{align*}
  \max_{k \in [K]} \check{V}_{k,h}(s) = \check{V}_{i,h}(s)
  &\le \min_{b \in \cB} \sum_{a \in \cA} \bar{\mu}_h(a \mid s)\tilde{Q}_{i,h}^-(s, a, b)
   \le \min_{b \in \cB} \sum_{a \in \cA} \bar{\mu}_h(a \mid s) Q_h^{\bar{\mu}, \dagger}(s, a, b)
   = V_h^{\bar{\mu}, \dagger}(s), \\
  \min_{k \in [K]} \hat{V}_{k,h}(s) = \hat{V}_{j,h}(s)
  &\ge \max_{a \in \cA} \sum_{b \in \cB} \bar{\nu}_h(b \mid s)\tilde{Q}_{j,h}^+(s, a, b)
   \ge \max_{a \in \cA} \sum_{b \in \cB} \bar{\nu}_h(b \mid s) Q_h^{\dagger, \bar{\nu}}(s, a, b)
   = V_h^{\dagger, \bar{\nu}}(s),
\end{align*}
where the first inequality in each row uses \eqref{eq:cce-guarantees} with \eqref{eq:cert-policy}, the second substitutes the preceding bounds on $\tilde{Q}_{i,h}^-$ and $\tilde{Q}_{j,h}^+$, and the last equality applies \eqref{eq:bellman-br1}--\eqref{eq:bellman-br2}. This closes the induction for \eqref{eq:cert-sandwich}.

Since $(\hat{V}_{k,1}, \check{V}_{k,1})$ is $\cF_{k-1}$-measurable (Lines~\ref{line:det-switch}--\ref{line:carry}), $(\hat{V}_{k,1}(s_1^k) - \check{V}_{k,1}(s_1^k))_+ \in [0, H]$ is adapted to $\{\cF_k\}_{k=0}^K$ with $\EE[(\hat{V}_{k,1}(s_1^k) - \check{V}_{k,1}(s_1^k))_+ \mid \cF_{k-1}] = \EE_{s_1 \sim \rho}[(\hat{V}_{k,1}(s_1) - \check{V}_{k,1}(s_1))_+]$. Applying Lemma~\ref{lem:mult-freedman} along $\{\cF_k\}_{k=0}^K$ with $R = H$ and $\delta' = \delta / 2$ and taking a union bound with Lemmas~\ref{lem:reg-good} and~\ref{lem:across-ep} gives, with probability at least $1 - \delta$,
\begin{align*}
  \EE_{s_1 \sim \rho}\Big[V_1^{\dagger, \bar{\nu}}(s_1) - V_1^{\bar{\mu}, \dagger}(s_1)\Big]
  &\le \EE_{s_1 \sim \rho}\Big[\min_{k \in [K]} \hat{V}_{k,1}(s_1) - \max_{k \in [K]} \check{V}_{k,1}(s_1)\Big] \\
  &\le \frac{1}{K}\sum_{k=1}^K \EE_{s_1 \sim \rho}\Big[\big(\hat{V}_{k,1}(s_1) - \check{V}_{k,1}(s_1)\big)_+\Big] \\
  &\le \frac{2}{K}\sum_{k=1}^K \big(\hat{V}_{k,1}(s_1^k) - \check{V}_{k,1}(s_1^k)\big)_+ + \frac{4 H \ln(4/\delta)}{K} \\
  &\le \frac{2}{K}\sum_{k \notin \cK_{\mathrm{exp}}} \Big(\hat{V}_{k,1}(s_1^k) - \check{V}_{k,1}(s_1^k)\Big) + \frac{2}{K}\sum_{k \in \cK_{\mathrm{exp}}} W_{k,1}(s_1^k) + \frac{4 H \ln(4/\delta)}{K} \\
  &= O\bigg(d\sqrt{\frac{H^3 \iota \iota_\delta^2}{K}} + \frac{d^4 H^4 \iota \iota_\delta^2}{K}\bigg),
\end{align*}
where the first inequality applies \eqref{eq:cert-sandwich} at $h = 1$, the third applies Lemma~\ref{lem:mult-freedman}, the fourth uses $0 \le \hat{V}_{k,1} - \check{V}_{k,1} \le W_{k,1}$ on $\cE_{\mathrm{reg}}$ (Lemma~\ref{lem:two-ep} with $i = j = k$), and the equality substitutes \eqref{eq:normal-regret-final} and \eqref{eq:exp-W-sum}. This proves \eqref{eq:pac-bound}, and setting $K = \tilde{O}(d^2 H^3 / \epsilon^2 + d^4 H^4 / \epsilon)$ ensures $\EE_{s_1 \sim \rho}[V_1^{\dagger, \bar{\nu}}(s_1) - V_1^{\bar{\mu}, \dagger}(s_1)] \le \epsilon$ for any $\epsilon \in (0, H]$.
\end{proof}

\section{Proof of Lemmas in Appendix~\ref{section:proof_main}}\label{app:proof-lemmas}

This appendix establishes Lemmas~\ref{lem:reg-good}--\ref{lem:across-ep}. Appendix~\ref{app:sub-rounding} proves the deterministic properties of outward rounding, normalized feature leverages, rare switching, and the cardinality of the rounded value-function class. Appendix~\ref{app:sub-consequences} derives the deterministic single-episode and two-episode consequences of the regression-confidence events $\cE_{\mathrm{reg}, m, h'}$. Appendix~\ref{app:sub-conc} proves Lemma~\ref{lem:reg-good} by combining variance-masked Bernstein concentration with a backward-in-$h$, forward-in-$k$ induction, and Appendix~\ref{app:sub-rollout} proves the rollout and potential-transfer bounds in Lemmas~\ref{lem:within-unroll}--\ref{lem:across-ep}.

\subsection{Outward Rounding, Leverage Bounds, and Function-Class Cardinality}\label{app:sub-rounding}

To analyze the outward parameter rounding in Line~\ref{line:round} of Algorithm~\ref{alg:main} (specified explicitly via \eqref{eq:scalar-round} in Appendix~\ref{app:find-cce-round}), define for each update episode $k$ and stage $h \in [H]$ (with $\bphi = \bphi(s, a, b)$) the unrounded comparison scores
\begin{align}
  \overline{U}_{k,h}(s, a, b) &\coloneqq \Big[\big(\dotp{\hat{\ub}_{k,h}}{\bphi}\big)_+ + 5\beta\norm{\bphi}_{\bSigma_{k,h}^{-1}} + 2\varepsilon_0\Big]_{[0, H]}, \label{eq:Ubar-def}\\
  \overline{Q}_{k,h}(s, a, b) &\coloneqq \Big[r_h(s, a, b) + \dotp{\hat{\wb}_{k,h}}{\bphi} + \beta\norm{\bphi}_{\bSigma_{k,h}^{-1}}\Big]_{[0, H]}, \label{eq:Qbar-single}\\
  \underline{Q}_{k,h}(s, a, b) &\coloneqq \Big[r_h(s, a, b) + \dotp{\check{\wb}_{k,h}}{\bphi} - \beta\norm{\bphi}_{\bSigma_{k,h}^{-1}}\Big]_{[0, H]}. \label{eq:Qunder-single}
\end{align}

\begin{lemma}[Outward Rounding and Deterministic Envelope Floor]\label{lem:rounding}
Under \eqref{eq:param-choices}, for all $(k, h) \in [K] \times [H]$ and $(s, a, b) \in \cS \times \cA \times \cB$ (with $\bphi = \bphi(s, a, b)$),
\begin{align}
  0 \le \tilde{Q}_{k,h}^+(s, a, b) - \overline{Q}_{\bar{k}, h}(s, a, b) \le \varepsilon_0, &\quad
  0 \le \underline{Q}_{\bar{k}, h}(s, a, b) - \tilde{Q}_{k,h}^-(s, a, b) \le \varepsilon_0, \label{eq:outward-Q}\\
  0 \le U_{k,h}(s, a, b) - \overline{U}_{\bar{k}, h}(s, a, b) \le \varepsilon_0, &\quad
  U_{k,h}(s, a, b) \ge \min\big\{H,\, 5\beta\norm{\bphi}_{\bSigma_{\bar{k}, h}^{-1}} + 2\varepsilon_0\big\} \ge \norm{\bphi}_{\bSigma_{k,h}^{-1}}. \label{eq:det-U-floor}
\end{align}
\end{lemma}

\begin{proof}[Proof of Lemma~\ref{lem:rounding}]
For each $\wb \in \{\hat{\ub}_{\bar{k}, h}, \hat{\wb}_{\bar{k}, h}, \check{\wb}_{\bar{k}, h}\}$ with target $g \in \{W_{\bar{k}, h+1}, \hat{V}_{\bar{k}, h+1}, \check{V}_{\bar{k}, h+1}\}$, we have
\begin{align*}
  H^{-2}\norm{\wb}_2^2
  \le H^{-2}\norm{\wb}_2^2 + \sum_{i=1}^{\bar{k}-1} \sigma_{i,h}^{-2}\big(\dotp{\bphi_h^i}{\wb} - g(s_{h+1}^i)\big)^2
  \le \sum_{i=1}^{\bar{k}-1} \sigma_{i,h}^{-2} g(s_{h+1}^i)^2
  \le K H,
\end{align*}
where the second inequality compares the ridge objective at its minimizer $\wb$ against $\zero$, and the third uses $\sigma_{i,h} \ge \sqrt{H}$ and $g \in [0, H]$. Thus $\norm{\wb}_2 \le H^{3/2}\sqrt{dK}$, while $\zero \preceq \bSigma_{\bar{k}, h}^{-1} \preceq H^2 \Ib_d$. Under $\delta_{\mathrm{v}} = \varepsilon_0 / (2\sqrt{d})$ and $\delta_{\mathrm{m}} = \varepsilon_0^2 / (200 d \beta^2)$ in Appendix~\ref{app:find-cce-round}, \eqref{eq:scalar-round} yields $\norm{\wb^{\pm} - \wb}_2 \le \sqrt{d}\,\delta_{\mathrm{v}} / 2 = \varepsilon_0 / 4$ and $\norm{\tilde{\bSigma}_{\bar{k}, h}^{-1} - \bSigma_{\bar{k}, h}^{-1}}_F \le d\,\delta_{\mathrm{m}} / 2 = \varepsilon_0^2 / (400\beta^2)$, so for every $\norm{\bphi}_2 \le 1$,
\begin{align*}
  \big|\dotp{\wb^{\pm} - \wb}{\bphi}\big| \le \frac{\varepsilon_0}{4}, \qquad
  5\beta\Big|\sqrt{\big(\bphi^\top \tilde{\bSigma}_{\bar{k}, h}^{-1}\bphi\big)_+} - \norm{\bphi}_{\bSigma_{\bar{k}, h}^{-1}}\Big|
  \le 5\beta\sqrt{\norm{\tilde{\bSigma}_{\bar{k}, h}^{-1} - \bSigma_{\bar{k}, h}^{-1}}_F}
  \le \frac{\varepsilon_0}{4},
\end{align*}
where the second bound uses $|\sqrt{(u)_+} - \sqrt{v}| \le \sqrt{|u - v|}$ for $v \ge 0$. Combining these two bounds gives
\begin{align*}
  0 &\le \Big(\dotp{\wb_{\bar{k}, h}^+}{\bphi} + \beta\sqrt{\big(\bphi^\top \tilde{\bSigma}_{\bar{k}, h}^{-1}\bphi\big)_+} + \frac{\varepsilon_0}{2}\Big) - \Big(\dotp{\hat{\wb}_{\bar{k}, h}}{\bphi} + \beta\norm{\bphi}_{\bSigma_{\bar{k}, h}^{-1}}\Big) \le \varepsilon_0, \\
  0 &\le \Big(\dotp{\check{\wb}_{\bar{k}, h}}{\bphi} - \beta\norm{\bphi}_{\bSigma_{\bar{k}, h}^{-1}}\Big) - \Big(\dotp{\wb_{\bar{k}, h}^-}{\bphi} - \beta\sqrt{\big(\bphi^\top \tilde{\bSigma}_{\bar{k}, h}^{-1}\bphi\big)_+} - \frac{\varepsilon_0}{2}\Big) \le \varepsilon_0, \\
  0 &\le \Big(\big(\dotp{\ub_{\bar{k}, h}^+}{\bphi}\big)_+ + 5\beta\sqrt{\big(\bphi^\top \tilde{\bSigma}_{\bar{k}, h}^{-1}\bphi\big)_+} + \frac{5}{2}\varepsilon_0\Big) - \Big(\big(\dotp{\hat{\ub}_{\bar{k}, h}}{\bphi}\big)_+ + 5\beta\norm{\bphi}_{\bSigma_{\bar{k}, h}^{-1}} + 2\varepsilon_0\Big) \le \varepsilon_0,
\end{align*}
where the third line also uses $|(u)_+ - (v)_+| \le |u - v|$. Adding $r_h(s, a, b)$ in the first two lines and applying $0 \le [u]_{[0, H]} - [v]_{[0, H]} \le u - v$ (for $v \le u$) across \eqref{eq:U-round-def}--\eqref{eq:Qminus-round-def} and \eqref{eq:Ubar-def}--\eqref{eq:Qunder-single} yields \eqref{eq:outward-Q} and the first part of \eqref{eq:det-U-floor}. Finally,
\begin{align*}
  U_{k,h}(s, a, b)
  \ge \overline{U}_{\bar{k}, h}(s, a, b)
  \ge \min\big\{H,\, 5\beta\norm{\bphi}_{\bSigma_{\bar{k}, h}^{-1}} + 2\varepsilon_0\big\}
  \ge \min\big\{H,\, 5\beta\norm{\bphi}_{\bSigma_{k,h}^{-1}}\big\}
  \ge \norm{\bphi}_{\bSigma_{k,h}^{-1}},
\end{align*}
where the second inequality drops $(\dotp{\hat{\ub}_{\bar{k}, h}}{\bphi})_+ \ge 0$ in \eqref{eq:Ubar-def}, the third uses $\bSigma_{\bar{k}, h} \preceq \bSigma_{k,h}$, and the fourth uses $\norm{\bphi}_{\bSigma_{k,h}^{-1}} \le H$ and $5\beta > 1$.
\end{proof}

\begin{lemma}[Leverage Bounds, Elliptical Potential, and Rare Switching]\label{lem:leverage}
Under \eqref{eq:param-choices}, for all $(k, h) \in [K] \times [H]$, we have $\sigma_{k,h} \ge \sqrt{H} \ge 1$, $\norm{\xb_{k,h}}_2 \le H^{-1/2}$, and
\begin{align}\label{eq:det-leverage}
  \frac{\norm{\bphi_h^k}_{\bSigma_{k,h}^{-1}}}{\sigma_{k,h}^2} \le \frac{1}{4 d^2 H}, \qquad
  \sum_{i=1}^K \norm{\xb_{i,h}}_{\bSigma_{i,h}^{-1}}^2 \le 2 d \iota.
\end{align}
Moreover, Line~\ref{line:det-switch} of Algorithm~\ref{alg:main} triggers at most $1 + d H \iota / \ln 2$ times across all $K$ episodes, and $\norm{\bphi}_{\bSigma_{\bar{k}, h}^{-1}} \le \sqrt{2}\norm{\bphi}_{\bSigma_{k,h}^{-1}}$ holds for all $\bphi \in \RR^d$.
\end{lemma}

\begin{proof}[Proof of Lemma~\ref{lem:leverage}]
By \eqref{eq:sigma-def} and \eqref{eq:det-U-floor}, $\sigma_{k,h}^2 \ge \max\{H,\, 4 d^2 H \norm{\bphi_h^k}_{\bSigma_{k,h}^{-1}}\}$, so $\norm{\xb_{k,h}}_2 \le H^{-1/2}$ and
\begin{align*}
  \frac{\norm{\bphi_h^k}_{\bSigma_{k,h}^{-1}}}{\sigma_{k,h}^2} \le \frac{1}{4 d^2 H}, \qquad
  \norm{\xb_{k,h}}_{\bSigma_{k,h}^{-1}}^2
  = \frac{\norm{\bphi_h^k}_{\bSigma_{k,h}^{-1}}^2}{\sigma_{k,h}^2}
  \le \frac{1}{4 d^2} < 1,
\end{align*}
where the second bound uses $\norm{\bphi_h^k}_{\bSigma_{k,h}^{-1}} \le H$. Consequently, for each $h \in [H]$,
\begin{align}\label{eq:det-ratio-bound}
  \frac{\det(\bSigma_{K+1, h})}{\det(\bSigma_{1, h})} \le \Big(1 + \frac{H K}{d}\Big)^d \le e^{d\iota}, \qquad
  \sum_{i=1}^K \norm{\xb_{i,h}}_{\bSigma_{i,h}^{-1}}^2 \le 2\ln\frac{\det(\bSigma_{K+1, h})}{\det(\bSigma_{1, h})} \le 2 d \iota,
\end{align}
where we applied Lemma~\ref{lem:app-elliptical}(a)--(b) to \eqref{eq:cov-def} with $(\lambda_0, L^2) = (H^{-2}, H^{-1})$ and $\norm{\xb_{i,h}}_{\bSigma_{i,h}^{-1}}^2 < 1$. Next,
\begin{align*}
  \#\big\{k \in [K] : k = \bar{k}\big\}
  \le 1 + \sum_{h=1}^H \log_2\frac{\det(\bSigma_{K+1, h})}{\det(\bSigma_{1, h})}
  \le 1 + \frac{d H \iota}{\ln 2},
\end{align*}
where the first inequality holds because $\det(\bSigma_{k,h})$ is non-decreasing in $k$ and at least doubles at some stage $h' \in [H]$ on every update episode $k = \bar{k} > 1$, and the second uses \eqref{eq:det-ratio-bound}. Finally, for every $\bphi \in \RR^d$,
\begin{align*}
  \norm{\bphi}_{\bSigma_{\bar{k}, h}^{-1}}^2
  \le \frac{\det(\bSigma_{k,h})}{\det(\bSigma_{\bar{k}, h})}\norm{\bphi}_{\bSigma_{k,h}^{-1}}^2
  \le 2\norm{\bphi}_{\bSigma_{k,h}^{-1}}^2,
\end{align*}
where the first inequality applies Lemma~\ref{lem:app-elliptical}(c) to $\bSigma_{\bar{k}, h} \preceq \bSigma_{k,h}$ and the second uses $\det(\bSigma_{k,h}) < 2\det(\bSigma_{\bar{k}, h})$ from Line~\ref{line:det-switch}.
\end{proof}

\begin{lemma}[Cardinality of the Rounded Function Class]\label{lem:grid-card}
Under \eqref{eq:param-choices}, for each $h \in [H+1]$, there exists a deterministic finite class $\cG_h$ of measurable triples $(W, \hat{V}, \check{V}) : \cS \to [0, H]^3$ with $\ln|\cG_h| \le 50 d^2 \iota_\delta$ such that $(W_{k,h}, \hat{V}_{k,h}, \check{V}_{k,h}) \in \cG_h$ for all $k \in [K]$.
\end{lemma}

\begin{proof}[Proof of Lemma~\ref{lem:grid-card}]
Set $\cG_{H+1} \coloneqq \{(0, 0, 0)\}$, and for $h \in [H]$ define $\cG_h$ as the image of the parameter grid of Appendix~\ref{app:find-cce-round} under the backup map \eqref{eq:U-round-def}--\eqref{eq:W-def} and Algorithm~\ref{alg:find-cce}. By Lemma~\ref{lem:find-cce} and Line~\ref{line:round} of Algorithm~\ref{alg:main}, every triple in $\cG_h$ is measurable and $[0, H]^3$-valued, and $(W_{k,h}, \hat{V}_{k,h}, \check{V}_{k,h}) \in \cG_h$ for all $k \in [K]$. Moreover, the per-entry grid sizes of \eqref{eq:scalar-round} satisfy
\begin{align*}
  \frac{5 H^{3/2}\sqrt{dK}}{\delta_{\mathrm{v}}}
  &= 160\, d^4 H^{9/2} K^{3/2}
   < e^{6\iota_\delta}, \\
  \frac{5 H^2}{\delta_{\mathrm{m}}}
  &= 256000\, d^7 H^8 K^2 \beta^2
   \le (8000^2 \cdot 256000)\, d^8 H^8 K^2 \iota_\delta^2
   < e^{31\iota_\delta},
\end{align*}
where we substituted $\varepsilon_0 = (16 d^3 H^3 K)^{-1}$, $\delta_{\mathrm{v}} = \varepsilon_0 / (2\sqrt{d})$, and $\delta_{\mathrm{m}} = \varepsilon_0^2 / (200 d \beta^2)$ together with $\beta \le 8000\sqrt{d}\,\iota_\delta$ and $d H K / \delta = e^{\iota_\delta - 1}$ from \eqref{eq:param-choices}. Counting the $3 d$ coordinates of $(\ub^+, \wb^+, \wb^-)$ and the $d(d + 1) / 2 \le d^2$ upper-triangular entries of $\tilde{\bSigma}^{-1}$ yields
\begin{align*}
  \ln|\cG_h|
  \le 3 d \ln\frac{5 H^{3/2}\sqrt{dK}}{\delta_{\mathrm{v}}} + \frac{d(d + 1)}{2}\ln\frac{5 H^2}{\delta_{\mathrm{m}}}
  \le 18 d \iota_\delta + 31 d^2 \iota_\delta
  \le 50 d^2 \iota_\delta.
\end{align*}
\end{proof}

\subsection{Consequences of Regression Confidence and Two-Episode Comparison}\label{app:sub-consequences}

We now derive the deterministic consequences of the regression-confidence events $\cE_{\mathrm{reg}, m, h'}$ in \eqref{eq:E-reg-def}: single-episode optimism, pessimism, and confidence widths (Lemma~\ref{lem:single-ep}), two-episode future-gap and envelope comparison (Lemma~\ref{lem:two-ep}), and the stage-wise variance sandwich (Lemma~\ref{lem:var-sandwich}).

\begin{lemma}[Optimism, Pessimism, and One-Step Confidence Bounds]\label{lem:single-ep}
Fix an episode $m \in [K]$ and stage $h \in [H]$, and suppose $\cE_{\mathrm{reg}, m, h'}$ holds for all $h' \in \{h, \dots, H\}$. Writing $\bphi = \bphi(s, a, b)$, every $(s, a, b) \in \cS \times \cA \times \cB$ satisfies
\begin{align}
  \check{V}_{m,h}(s) \le V_h^{\mu^{\mathrm{cce}, m}, \dagger}(s)
  &\le V_h^*(s)
   \le V_h^{\dagger, \nu^{\mathrm{cce}, m}}(s)
   \le \hat{V}_{m,h}(s), \label{eq:ind-opt-pess}\\
  \check{V}_{m,h}(s)
  &\le V_h^{\pi^{\mathrm{cce}, m}}(s)
   \le \hat{V}_{m,h}(s), \label{eq:ind-cce-val}\\
  \tilde{Q}_{m,h}^+(s, a, b) - \tilde{Q}_{m,h}^-(s, a, b)
  &\le \min\Big\{H,\, [\PP_h(\hat{V}_{m,h+1} - \check{V}_{m,h+1})](s, a, b) + 4\beta\norm{\bphi}_{\bSigma_{\bar{m}, h}^{-1}} + 2\varepsilon_0\Big\}, \label{eq:Q-width-m}\\
  U_{m,h}(s, a, b)
  &\ge \min\Big\{H,\, [\PP_h W_{m,h+1}](s, a, b) + 4\beta\norm{\bphi}_{\bSigma_{\bar{m}, h}^{-1}} + 2\varepsilon_0\Big\}, \label{eq:ind-U-lower}\\
  U_{m,h}(s, a, b)
  &\le \min\Big\{H,\, [\PP_h W_{m,h+1}](s, a, b) + 6\beta\norm{\bphi}_{\bSigma_{\bar{m}, h}^{-1}} + 3\varepsilon_0\Big\}. \label{eq:ind-U-upper}
\end{align}
\end{lemma}

\begin{proof}[Proof of Lemma~\ref{lem:single-ep}]
We first bound $U_{m,h}$. We have
\begin{align*}
  \big|\big(\dotp{\hat{\ub}_{\bar{m}, h}}{\bphi}\big)_+ - [\PP_h W_{m,h+1}](s, a, b)\big|
  \le \big|\dotp{\hat{\ub}_{\bar{m}, h} - \wb_h(W_{m,h+1})}{\bphi}\big|
  \le \beta\norm{\bphi}_{\bSigma_{\bar{m}, h}^{-1}},
\end{align*}
where the first inequality uses $[\PP_h W_{m,h+1}](s, a, b) = \dotp{\wb_h(W_{m,h+1})}{\bphi} \ge 0$ and $|(u)_+ - (v)_+| \le |u - v|$, and the second applies Cauchy--Schwarz and $\cE_{\mathrm{reg}, m, h}$ in \eqref{eq:E-reg-def}. Substituting this bound into $\overline{U}_{\bar{m}, h}$ in \eqref{eq:Ubar-def} and applying $0 \le U_{m,h} - \overline{U}_{\bar{m}, h} \le \varepsilon_0$ from \eqref{eq:det-U-floor} yields \eqref{eq:ind-U-lower}--\eqref{eq:ind-U-upper}.

Next, we prove \eqref{eq:ind-opt-pess}--\eqref{eq:ind-cce-val} by backward induction on $h' = H, \dots, h$ (all values vanish at stage $H + 1$). Fix $h' \in \{h, \dots, H\}$ and assume \eqref{eq:ind-opt-pess}--\eqref{eq:ind-cce-val} hold at stage $h' + 1$. Entrywise on $\cS \times \cA \times \cB$, we have
\begin{alignat*}{3}
  \tilde{Q}_{m,h'}^-
  &\le \underline{Q}_{\bar{m}, h'}
  &&\le \big[r_{h'} + \PP_{h'} \check{V}_{m,h'+1}\big]_{[0, H]}
  &&\le \min\Big\{Q_{h'}^{\mu^{\mathrm{cce}, m}, \dagger},\, r_{h'} + \PP_{h'} V_{h'+1}^{\pi^{\mathrm{cce}, m}}\Big\}, \\
  \tilde{Q}_{m,h'}^+
  &\ge \overline{Q}_{\bar{m}, h'}
  &&\ge \big[r_{h'} + \PP_{h'} \hat{V}_{m,h'+1}\big]_{[0, H]}
  &&\ge \max\Big\{Q_{h'}^{\dagger, \nu^{\mathrm{cce}, m}},\, r_{h'} + \PP_{h'} V_{h'+1}^{\pi^{\mathrm{cce}, m}}\Big\},
\end{alignat*}
where the first inequality in each row uses \eqref{eq:outward-Q}, the second uses \eqref{eq:Qbar-single}--\eqref{eq:Qunder-single} and $\cE_{\mathrm{reg}, m, h'}$, and the third uses the stage-$(h' + 1)$ hypothesis together with \eqref{eq:bellman-br1}--\eqref{eq:bellman-nash} and $Q_{h'}^{\mu^{\mathrm{cce}, m}, \dagger}, Q_{h'}^{\dagger, \nu^{\mathrm{cce}, m}}, r_{h'} + \PP_{h'} V_{h'+1}^{\pi^{\mathrm{cce}, m}} \in [0, H]$. Consequently, for every $s \in \cS$,
\begin{align*}
  \check{V}_{m,h'}(s)
  &= \DD_{\pi_{h'}^{\mathrm{cce}, m}(s)}\big[\tilde{Q}_{m,h'}^-(s)\big]
   \le V_{h'}^{\pi^{\mathrm{cce}, m}}(s)
   \le \DD_{\pi_{h'}^{\mathrm{cce}, m}(s)}\big[\tilde{Q}_{m,h'}^+(s)\big]
   = \hat{V}_{m,h'}(s), \\
  \check{V}_{m,h'}(s)
  &\le \min_{b' \in \cB} \sum_{a \in \cA} \mu_{h'}^{\mathrm{cce}, m}(a \mid s)\tilde{Q}_{m,h'}^-(s, a, b')
   \le \min_{b' \in \cB} \sum_{a \in \cA} \mu_{h'}^{\mathrm{cce}, m}(a \mid s) Q_{h'}^{\mu^{\mathrm{cce}, m}, \dagger}(s, a, b')
   = V_{h'}^{\mu^{\mathrm{cce}, m}, \dagger}(s), \\
  \hat{V}_{m,h'}(s)
  &\ge \max_{a' \in \cA} \sum_{b \in \cB} \nu_{h'}^{\mathrm{cce}, m}(b \mid s)\tilde{Q}_{m,h'}^+(s, a', b)
   \ge \max_{a' \in \cA} \sum_{b \in \cB} \nu_{h'}^{\mathrm{cce}, m}(b \mid s) Q_{h'}^{\dagger, \nu^{\mathrm{cce}, m}}(s, a', b)
   = V_{h'}^{\dagger, \nu^{\mathrm{cce}, m}}(s),
\end{align*}
where the first line uses the policy Bellman equation of $V_{h'}^{\pi^{\mathrm{cce}, m}}$, and the second and third lines combine \eqref{eq:cce-guarantees} of Lemma~\ref{lem:find-cce} with \eqref{eq:bellman-br1}--\eqref{eq:bellman-br2}. This closes the backward induction for \eqref{eq:ind-opt-pess}--\eqref{eq:ind-cce-val}.

Finally, since $\hat{V}_{m,h+1} \ge \check{V}_{m,h+1}$ (trivially at $h = H$ and by \eqref{eq:ind-opt-pess} at stage $h + 1$ when $h < H$) and $\tilde{Q}_{m,h}^+, \tilde{Q}_{m,h}^- \in [0, H]$, we have
\begin{align*}
  \tilde{Q}_{m,h}^+(s, a, b) - \tilde{Q}_{m,h}^-(s, a, b)
  &\le \min\Big\{H,\, \overline{Q}_{\bar{m}, h}(s, a, b) - \underline{Q}_{\bar{m}, h}(s, a, b) + 2\varepsilon_0\Big\} \\
  &\le \min\Big\{H,\, [\PP_h(\hat{V}_{m,h+1} - \check{V}_{m,h+1})](s, a, b) + 4\beta\norm{\bphi}_{\bSigma_{\bar{m}, h}^{-1}} + 2\varepsilon_0\Big\},
\end{align*}
where the first inequality uses \eqref{eq:outward-Q} and the second uses $1$-Lipschitzness of $[\cdot]_{[0, H]}$ together with $\cE_{\mathrm{reg}, m, h}$. This proves \eqref{eq:Q-width-m}.
\end{proof}

\begin{lemma}[Two-Episode Future-Gap and Envelope Comparison]\label{lem:two-ep}
Fix episodes $1 \le i \le j \le K$ and stage $h \in [H]$, and suppose $\cE_{\mathrm{reg}, m, h'}$ holds for $m \in \{i, j\}$ and all $h' \in \{h, \dots, H\}$. Then every $s \in \cS$ satisfies
\begin{align}\label{eq:ind-cross}
  0 \le \hat{V}_{j,h}(s) - \check{V}_{j,h}(s) \le W_{i,h}(s), \qquad
  W_{j,h}(s) \le 2 W_{i,h}(s).
\end{align}
\end{lemma}

\begin{proof}[Proof of Lemma~\ref{lem:two-ep}]
We induct backward on $h' = H, \dots, h$ (all values vanish at stage $H + 1$). Fix $h' \in \{h, \dots, H\}$ and assume \eqref{eq:ind-cross} holds at stage $h' + 1$. For every $(s, a, b) \in \cS \times \cA \times \cB$ with $\bphi = \bphi(s, a, b)$, we have
\begin{align*}
  \tilde{Q}_{j,h'}^+(s, a, b) - \tilde{Q}_{j,h'}^-(s, a, b)
  &\le \min\Big\{H,\, [\PP_{h'} W_{i,h'+1}](s, a, b) + 4\beta\norm{\bphi}_{\bSigma_{\bar{i}, h'}^{-1}} + 2\varepsilon_0\Big\}
   \le U_{i,h'}(s, a, b), \\
  U_{j,h'}(s, a, b)
  &\le \min\Big\{H,\, 2[\PP_{h'} W_{i,h'+1}](s, a, b) + 6\beta\norm{\bphi}_{\bSigma_{\bar{i}, h'}^{-1}} + 3\varepsilon_0\Big\}
   \le 2 U_{i,h'}(s, a, b),
\end{align*}
where the first inequality in each row substitutes the stage-$(h' + 1)$ hypothesis and $\bSigma_{\bar{i}, h'} \preceq \bSigma_{\bar{j}, h'}$ (since $\bar{i} \le \bar{j}$) into \eqref{eq:Q-width-m} and \eqref{eq:ind-U-upper} at episode~$j$, and the second applies \eqref{eq:ind-U-lower} at episode~$i$. Consequently, for every $s \in \cS$,
\begin{align*}
  0 \le \hat{V}_{j,h'}(s) - \check{V}_{j,h'}(s)
  &= \DD_{\pi_{h'}^{\mathrm{cce}, j}(s)}\big[\tilde{Q}_{j,h'}^+(s) - \tilde{Q}_{j,h'}^-(s)\big]
   \le \DD_{\pi_{h'}^{\mathrm{cce}, j}(s)}\big[U_{i,h'}(s)\big]
   \le W_{i,h'}(s), \\
  W_{j,h'}(s)
  &= \max_{(a, b) \in \cA \times \cB} U_{j,h'}(s, a, b)
   \le 2\max_{(a, b) \in \cA \times \cB} U_{i,h'}(s, a, b)
   = 2 W_{i,h'}(s),
\end{align*}
where the first row uses $\hat{V}_{j,h'}(s) \ge \check{V}_{j,h'}(s)$ from \eqref{eq:ind-opt-pess}, the \findcce{} gap identity of Lemma~\ref{lem:find-cce}, and \eqref{eq:W-def}. This closes the backward induction and establishes \eqref{eq:ind-cross}.
\end{proof}

\begin{lemma}[Stage-Wise Variance Sandwich]\label{lem:var-sandwich}
Fix an episode $m \in [K]$ and stage $h \in [H]$, and suppose $\cE_{\mathrm{reg}, m, h'}$ holds for all $h' \in \{h, \dots, H\}$. At the visited triple $(s_h^m, a_h^m, b_h^m)$,
\begin{align}
  H + [\VV_h V_{h+1}^*](s_h^m, a_h^m, b_h^m)
  &\le \sigma_{m,h}^2 \notag\\
  &\le H + \big[\VV_h V_{h+1}^{\pi^{\mathrm{cce}, m}}\big](s_h^m, a_h^m, b_h^m) + 7 d^2 H U_{m,h}(s_h^m, a_h^m, b_h^m). \label{eq:ind-var}
\end{align}
\end{lemma}

\begin{proof}[Proof of Lemma~\ref{lem:var-sandwich}]
By \eqref{eq:ind-opt-pess}--\eqref{eq:ind-cce-val} of Lemma~\ref{lem:single-ep} and Lemma~\ref{lem:two-ep} (with $i = j = m$) at stage $h + 1$ when $h < H$ (and trivially when $h = H$), each $g \in \{V_{h+1}^*, V_{h+1}^{\pi^{\mathrm{cce}, m}}\}$ satisfies $0 \le \hat{V}_{m,h+1} - g \le \hat{V}_{m,h+1} - \check{V}_{m,h+1} \le W_{m,h+1}$. At $(s_h^m, a_h^m, b_h^m)$,
\begin{align*}
  &\big|[\bar{\VV}_{m,h}\hat{V}_{m,h+1}](s_h^m, a_h^m, b_h^m) - [\VV_h g](s_h^m, a_h^m, b_h^m)\big| \\
  &\quad \le \big|[\bar{\VV}_{m,h}\hat{V}_{m,h+1}](s_h^m, a_h^m, b_h^m) - [\VV_h \hat{V}_{m,h+1}](s_h^m, a_h^m, b_h^m)\big| \\*
  &\qquad + \big|[\VV_h \hat{V}_{m,h+1}](s_h^m, a_h^m, b_h^m) - [\VV_h g](s_h^m, a_h^m, b_h^m)\big| \\
  &\quad \le \min\big\{H^2,\, 4 H \beta\norm{\bphi_h^m}_{\bSigma_{\bar{m}, h}^{-1}}\big\} + 2 H[\PP_h W_{m,h+1}](s_h^m, a_h^m, b_h^m) \\
  &\quad \le 3 H U_{m,h}(s_h^m, a_h^m, b_h^m),
\end{align*}
where the second inequality bounds the variance estimation error via \eqref{eq:cond-var-op}, \eqref{eq:emp-var}, and $\cE_{\mathrm{reg}, m, h}$ (using $1$-Lipschitzness of $[\cdot]_{[0, H^2]}$ and global $2 H$-Lipschitzness of $[\cdot]_{[0, H]}^2$) and the variance difference via Lemma~\ref{lem:sq-var}, and the third inequality uses $U_{m,h} \ge \min\{H,\, 5\beta\norm{\bphi}_{\bSigma_{\bar{m}, h}^{-1}} + 2\varepsilon_0\}$ from \eqref{eq:det-U-floor} together with $[\PP_h W_{m,h+1}] \le U_{m,h}$ from \eqref{eq:ind-U-lower}. Combining this bound at $g = V_{h+1}^*$ and $g = V_{h+1}^{\pi^{\mathrm{cce}, m}}$ with \eqref{eq:sigma-def} yields
\begin{align*}
  \sigma_{m,h}^2
  &\ge H + [\VV_h V_{h+1}^*](s_h^m, a_h^m, b_h^m) + (4 d^2 - 3) H U_{m,h}(s_h^m, a_h^m, b_h^m)
   \ge H + [\VV_h V_{h+1}^*](s_h^m, a_h^m, b_h^m), \\
  \sigma_{m,h}^2
  &\le H + \big[\VV_h V_{h+1}^{\pi^{\mathrm{cce}, m}}\big](s_h^m, a_h^m, b_h^m) + (4 d^2 + 3) H U_{m,h}(s_h^m, a_h^m, b_h^m) \\
  &\le H + \big[\VV_h V_{h+1}^{\pi^{\mathrm{cce}, m}}\big](s_h^m, a_h^m, b_h^m) + 7 d^2 H U_{m,h}(s_h^m, a_h^m, b_h^m),
\end{align*}
which is \eqref{eq:ind-var}.
\end{proof}

\subsection{Proof of Lemma~\ref{lem:reg-good}}\label{app:sub-conc}

For any deterministic measurable function $f : \cS \to [-H, H]$ and variance ratio $\alpha > 0$, define the $\cF_i$-measurable variance-masked normalized noise
\begin{align}\label{eq:eta-unfiltered}
  \eta_{i,h}(f, \alpha) \coloneqq \sigma_{i,h}^{-1}\Big(f(s_{h+1}^i) - [\PP_h f](s_h^i, a_h^i, b_h^i)\Big)\ind\Big\{[\VV_h f](s_h^i, a_h^i, b_h^i) \le \alpha\sigma_{i,h}^2\Big\}.
\end{align}
Setting $\beta_0 \coloneqq 1500\big(\sqrt{d\iota\iota_\delta} + \iota_\delta\big)$ (so $\beta = \sqrt{d} + 2\beta_0$ in \eqref{eq:param-choices}) and rescaling the two squared targets by $2 H$ so that all six target families map into $[-H, H]$ under $\alpha \in \{1, d^{-2}\}$, let $\cE_{\mathrm{conc}}$ denote the event that, simultaneously for all $(k, h) \in [K] \times [H]$ and all $(W, \hat{V}, \check{V}) \in \cG_{h+1}$,
\begin{align}
  \Big\|\sum_{i=1}^{k-1} \xb_{i,h}\eta_{i,h}(f, 1)\Big\|_{\bSigma_{k,h}^{-1}} &\le \beta_0
  \qquad \forall\, f \in \Big\{V_{h+1}^*,\, \frac{(V_{h+1}^*)^2}{2 H}\Big\}, \label{eq:conc-fixed}\\
  \Big\|\sum_{i=1}^{k-1} \xb_{i,h}\eta_{i,h}(f, d^{-2})\Big\|_{\bSigma_{k,h}^{-1}} &\le \beta_0
  \qquad \forall\, f \in \Big\{\hat{V} - V_{h+1}^*,\, V_{h+1}^* - \check{V},\, W,\, \frac{\hat{V}^2 - (V_{h+1}^*)^2}{2 H}\Big\}. \label{eq:conc-grid}
\end{align}

\begin{lemma}[Variance-Truncated Concentration]\label{lem:new-conc}
Under \eqref{eq:param-choices}, $\PP(\cE_{\mathrm{conc}}) \ge 1 - \delta / 32$.
\end{lemma}

\begin{proof}[Proof of Lemma~\ref{lem:new-conc}]
Fix $h \in [H]$, a deterministic measurable function $f : \cS \to [-H, H]$, and $\alpha > 0$. Along the stage-$h$ filtration $\{\cF_{i,h}\}_{i=1}^\infty$, $\xb_{i,h}$, $\sigma_{i,h} \ge \sqrt{H} \ge 1$, and the variance indicator in \eqref{eq:eta-unfiltered} are $\cF_{i,h}$-measurable (Lemma~\ref{lem:leverage}), while $\eta_{i,h}(f, \alpha)$ is $\cF_i$-measurable and hence $\cF_{i+1, h}$-measurable. Thus $\EE[\eta_{i,h}(f, \alpha) \mid \cF_{i,h}] = 0$, $\EE[\eta_{i,h}(f, \alpha)^2 \mid \cF_{i,h}] \le \alpha$, $|\eta_{i,h}(f, \alpha)| \le 2 H$ almost surely, and by \eqref{eq:det-leverage},
\begin{align*}
  |\eta_{i,h}(f, \alpha)|\min\big\{1, \norm{\xb_{i,h}}_{\bSigma_{i,h}^{-1}}\big\}
  \le \frac{2 H \norm{\bphi_h^i}_{\bSigma_{i,h}^{-1}}}{\sigma_{i,h}^2}
  \le \frac{1}{2 d^2}.
\end{align*}
Apply Lemma~\ref{lem:zhou-bernstein} to $\{\cF_{i,h}\}_{i=1}^\infty$ with $\xb_i = \xb_{i,h}$, $\eta_i = \eta_{i,h}(f, \alpha)$, $L = H^{-1/2}$, $\lambda_0 = H^{-2}$ (so $\ln(1 + K L^2 / (d\lambda_0)) \le \iota$), $\sigma_0 = \sqrt{\alpha}$, $R = 2 H$, and $\epsilon' = (d^2 \iota_\delta)^{-1} \in (0, R]$, allocating failure probability $\delta / (192 H)$ to each of the six families in \eqref{eq:conc-fixed}--\eqref{eq:conc-grid} and splitting $\delta / (192 H)$ uniformly across $|\cG_{h+1}|$ within each grid family in \eqref{eq:conc-grid}. Since $32 \cdot 192 H K^2(\ln(2 d^2 H \iota_\delta) + 1) / \delta < e^{10\iota_\delta}$, Lemma~\ref{lem:grid-card} implies $\ell_K \le 10\iota_\delta$ for \eqref{eq:conc-fixed} and $\ell_K \le 10\iota_\delta + \ln|\cG_{h+1}| \le 60 d^2 \iota_\delta$ for \eqref{eq:conc-grid}. Consequently, with probability at least $1 - \delta'$, simultaneously for all $k \in [K]$,
\begin{align*}
  \Big\|\sum_{i=1}^{k-1} \xb_{i,h}\eta_{i,h}(f, \alpha)\Big\|_{\bSigma_{k,h}^{-1}}
  \le 12\sqrt{\alpha d \iota \ell_K} + \frac{12\ell_K}{d^2} + \frac{6\ell_K}{d^2 \iota_\delta}
  \le 12\sqrt{60 d \iota \iota_\delta} + 720\iota_\delta + 360
  \le \beta_0,
\end{align*}
where the second inequality evaluates both $(\alpha, \ell_K) = (1, 10\iota_\delta)$ and $(\alpha, \ell_K) = (d^{-2}, 60 d^2 \iota_\delta)$. A union bound over the six families and $h \in [H]$ gives $\PP(\cE_{\mathrm{conc}}) \ge 1 - \delta / 32$.
\end{proof}

\begin{proof}[Proof of Lemma~\ref{lem:reg-good}]
Fix a sample path in $\cE_{\mathrm{conc}}$; we establish $\cE_{\mathrm{reg}, k, h}$ by backward induction on $h = H, \dots, 1$ and forward induction on $k = 1, \dots, K$, so that Lemma~\ref{lem:new-conc} yields $\PP(\cE_{\mathrm{reg}}) \ge \PP(\cE_{\mathrm{conc}}) \ge 1 - \delta / 32$. Fix $(k, h) \in [K] \times [H]$ and suppose $\cE_{\mathrm{reg}, m, h'}$ holds for all $m \in [K]$ and $h' > h$, and $\cE_{\mathrm{reg}, i, h}$ holds for all $i \in [k - 1]$. If $k > \bar{k}$, then $\cE_{\mathrm{reg}, k, h} = \cE_{\mathrm{reg}, \bar{k}, h}$ already holds by Line~\ref{line:carry} of Algorithm~\ref{alg:main} since $\bar{k} \in [k - 1]$, so assume $k = \bar{k}$ is an update episode.

For every $i \in [k - 1]$, Lemmas~\ref{lem:single-ep} and~\ref{lem:var-sandwich} apply at $(i, h)$, giving $[\PP_h W_{i,h+1}](s_h^i, a_h^i, b_h^i) \le U_{i,h}(s_h^i, a_h^i, b_h^i)$ and, together with Lemma~\ref{lem:sq-var},
\begin{align}\label{eq:var-mask-fixed}
  \Big[\VV_h\Big(\frac{(V_{h+1}^*)^2}{2 H}\Big)\Big](s_h^i, a_h^i, b_h^i)
  \le [\VV_h V_{h+1}^*](s_h^i, a_h^i, b_h^i)
  \le \sigma_{i,h}^2.
\end{align}
Moreover, $\check{V}_{k,h+1} \le V_{h+1}^* \le \hat{V}_{k,h+1}$, $\hat{V}_{k,h+1} - \check{V}_{k,h+1} \le W_{i,h+1}$, and $W_{k,h+1} \le 2 W_{i,h+1}$ hold trivially at $h = H$ and by Lemmas~\ref{lem:single-ep} and~\ref{lem:two-ep} applied to $(i, k)$ at stage $h + 1$ when $h < H$. Since $0 \le (x^2 - y^2) / (2 H) \le x - y$ for $0 \le y \le x \le H$, every residual target $f \in \{\hat{V}_{k,h+1} - V_{h+1}^*,\, V_{h+1}^* - \check{V}_{k,h+1},\, W_{k,h+1},\, (\hat{V}_{k,h+1}^2 - (V_{h+1}^*)^2) / (2 H)\}$ satisfies $0 \le f \le \min\{H, 2 W_{i,h+1}\}$, and hence by Lemma~\ref{lem:sq-var} and \eqref{eq:sigma-def},
\begin{align}\label{eq:var-mask-grid}
  [\VV_h f](s_h^i, a_h^i, b_h^i)
  &\le H[\PP_h f](s_h^i, a_h^i, b_h^i)
   \le 2 H[\PP_h W_{i,h+1}](s_h^i, a_h^i, b_h^i) \notag\\
  &\le 2 H U_{i,h}(s_h^i, a_h^i, b_h^i)
   \le d^{-2}\sigma_{i,h}^2.
\end{align}
Next, for any $g \in \{W_{k,h+1}, \hat{V}_{k,h+1}, \check{V}_{k,h+1}, \hat{V}_{k,h+1}^2\}$, we have
\begin{align}\label{eq:ridge-err-decomp}
  &\Big\|\bSigma_{k,h}^{-1}\sum_{i=1}^{k-1} \sigma_{i,h}^{-2}\bphi_h^i g(s_{h+1}^i) - \wb_h(g)\Big\|_{\bSigma_{k,h}} \notag\\
  &\quad = \Big\|-H^{-2}\wb_h(g) + \sum_{i=1}^{k-1} \xb_{i,h}\sigma_{i,h}^{-1}\Big(g(s_{h+1}^i) - [\PP_h g](s_h^i, a_h^i, b_h^i)\Big)\Big\|_{\bSigma_{k,h}^{-1}} \notag\\
  &\quad \le H^{-1}\norm{\wb_h(g)}_2 + \Big\|\sum_{i=1}^{k-1} \xb_{i,h}\sigma_{i,h}^{-1}\Big(g(s_{h+1}^i) - [\PP_h g](s_h^i, a_h^i, b_h^i)\Big)\Big\|_{\bSigma_{k,h}^{-1}},
\end{align}
where the equality substitutes $[\PP_h g](s_h^i, a_h^i, b_h^i) = \dotp{\wb_h(g)}{\bphi_h^i}$ from \eqref{eq:linear-moments} and \eqref{eq:cov-def}, and the inequality uses $\bSigma_{k,h}^{-1} \preceq H^2 \Ib_d$. Applying \eqref{eq:ridge-err-decomp} to \eqref{eq:u-wtilde-def}--\eqref{eq:w-hat-check-def} gives
\begin{align*}
  \norm{\hat{\ub}_{k,h} - \wb_h(W_{k,h+1})}_{\bSigma_{k,h}}
  &\le \sqrt{d} + \Big\|\sum_{i=1}^{k-1} \xb_{i,h}\eta_{i,h}(W_{k,h+1}, d^{-2})\Big\|_{\bSigma_{k,h}^{-1}}
   \le \beta, \\
  \norm{\hat{\wb}_{k,h} - \wb_h(\hat{V}_{k,h+1})}_{\bSigma_{k,h}}
  &\le \sqrt{d} + \Big\|\sum_{i=1}^{k-1} \xb_{i,h}\eta_{i,h}(V_{h+1}^*, 1)\Big\|_{\bSigma_{k,h}^{-1}} \\*
  &\quad + \Big\|\sum_{i=1}^{k-1} \xb_{i,h}\eta_{i,h}(\hat{V}_{k,h+1} - V_{h+1}^*, d^{-2})\Big\|_{\bSigma_{k,h}^{-1}}
   \le \beta, \\
  \norm{\check{\wb}_{k,h} - \wb_h(\check{V}_{k,h+1})}_{\bSigma_{k,h}}
  &\le \sqrt{d} + \Big\|\sum_{i=1}^{k-1} \xb_{i,h}\eta_{i,h}(V_{h+1}^*, 1)\Big\|_{\bSigma_{k,h}^{-1}} \\*
  &\quad + \Big\|\sum_{i=1}^{k-1} \xb_{i,h}\eta_{i,h}(V_{h+1}^* - \check{V}_{k,h+1}, d^{-2})\Big\|_{\bSigma_{k,h}^{-1}}
   \le \beta, \\
  \norm{\tilde{\wb}_{k,h} - \wb_h(\hat{V}_{k,h+1}^2)}_{\bSigma_{k,h}}
  &\le H\sqrt{d} + 2 H\Big\|\sum_{i=1}^{k-1} \xb_{i,h}\eta_{i,h}\Big(\frac{(V_{h+1}^*)^2}{2 H}, 1\Big)\Big\|_{\bSigma_{k,h}^{-1}} \\*
  &\quad + 2 H\Big\|\sum_{i=1}^{k-1} \xb_{i,h}\eta_{i,h}\Big(\frac{\hat{V}_{k,h+1}^2 - (V_{h+1}^*)^2}{2 H}, d^{-2}\Big)\Big\|_{\bSigma_{k,h}^{-1}}
   \le 2 H \beta,
\end{align*}
where the first inequality in each bound uses Assumption~\ref{ass:linear-mg} and \eqref{eq:var-mask-fixed}--\eqref{eq:var-mask-grid} (which set all six variance indicators in \eqref{eq:eta-unfiltered} to~$1$ across $i \in [k - 1]$), and the second applies \eqref{eq:conc-fixed}--\eqref{eq:conc-grid} on $\cE_{\mathrm{conc}}$ for $(W_{k,h+1}, \hat{V}_{k,h+1}, \check{V}_{k,h+1}) \in \cG_{h+1}$ (Lemma~\ref{lem:grid-card}) together with $\beta = \sqrt{d} + 2\beta_0$. This establishes $\cE_{\mathrm{reg}, k, h}$ and completes the induction.
\end{proof}

\subsection{Proofs of Lemmas~\ref{lem:within-unroll}, \ref{lem:within-var}, and~\ref{lem:across-ep}}\label{app:sub-rollout}

\begin{proof}[Proof of Lemma~\ref{lem:within-unroll}]
Because $\cF_{k,h}$ includes $(s_h^k, a_h^k, b_h^k)$ prior to drawing $s_{h+1}^k \sim \PP_h(\cdot \mid s_h^k, a_h^k, b_h^k)$, every bounded $\cF_{k,1}^-$-measurable function $f : \cS \to \RR$ satisfies
\begin{align}\label{eq:cond-trans}
  \EE\big[f(s_{h+1}^k) \bigm| \cF_{k,h}\big] = [\PP_h f](s_h^k, a_h^k, b_h^k).
\end{align}
Work on $\cE_{\mathrm{reg}, k} \in \cF_{k,1}^-$, where Lemma~\ref{lem:single-ep} holds at episode $k$ across all $h \in [H]$ and $\{k \in \cK_{\mathrm{exp}}\}$ together with $(\tilde{Q}_{k,h}^{\pm}, \hat{V}_{k,h}, \check{V}_{k,h}, U_{k,h}, W_{k,h}, \pi_h^k)$ are $\cF_{k,1}^-$-measurable. Evaluating \eqref{eq:Q-width-m} and \eqref{eq:ind-U-upper} at $(s_h^k, a_h^k, b_h^k)$ and using $\min\{H, u + v\} \le u + \min\{H, v\}$ ($u, v \ge 0$) with $B_{k,h}$ from \eqref{eq:Bkh-Yk-def} gives
\begin{align}
  \tilde{Q}_{k,h}^+(s_h^k, a_h^k, b_h^k) - \tilde{Q}_{k,h}^-(s_h^k, a_h^k, b_h^k)
  &\le [\PP_h(\hat{V}_{k,h+1} - \check{V}_{k,h+1})](s_h^k, a_h^k, b_h^k) + B_{k,h}, \label{eq:one-step-Q}\\
  U_{k,h}(s_h^k, a_h^k, b_h^k)
  &\le [\PP_h W_{k,h+1}](s_h^k, a_h^k, b_h^k) + B_{k,h}. \label{eq:one-step-U}
\end{align}
For $k \notin \cK_{\mathrm{exp}}$ and each $h \in [H]$, we have
\begin{align*}
  \EE\big[\hat{V}_{k,h}(s_h^k) - \check{V}_{k,h}(s_h^k) \bigm| \cF_{k,1}^-\big]
  &= \EE\big[\tilde{Q}_{k,h}^+(s_h^k, a_h^k, b_h^k) - \tilde{Q}_{k,h}^-(s_h^k, a_h^k, b_h^k) \bigm| \cF_{k,1}^-\big] \\
  &\le \EE\big[[\PP_h(\hat{V}_{k,h+1} - \check{V}_{k,h+1})](s_h^k, a_h^k, b_h^k) + B_{k,h} \bigm| \cF_{k,1}^-\big] \\
  &= \EE\big[\hat{V}_{k,h+1}(s_{h+1}^k) - \check{V}_{k,h+1}(s_{h+1}^k) \bigm| \cF_{k,1}^-\big] + \EE\big[B_{k,h} \bigm| \cF_{k,1}^-\big],
\end{align*}
where the first equality conditions on $\cF_{k,h}^-$ using $\pi_h^k = \pi_h^{\mathrm{cce}, k}$ (Line~\ref{line:set-cce}) and Lemma~\ref{lem:find-cce}, the inequality applies \eqref{eq:one-step-Q}, and the second equality conditions on $\cF_{k,h}$ via \eqref{eq:cond-trans}. Analogously, for $k \in \cK_{\mathrm{exp}}$ and each $h \in [H]$,
\begin{align*}
  \EE\big[W_{k,h}(s_h^k) \bigm| \cF_{k,1}^-\big]
  &= \EE\big[U_{k,h}(s_h^k, a_h^k, b_h^k) \bigm| \cF_{k,1}^-\big] \\
  &\le \EE\big[W_{k,h+1}(s_{h+1}^k) \bigm| \cF_{k,1}^-\big] + \EE\big[B_{k,h} \bigm| \cF_{k,1}^-\big],
\end{align*}
where the equality uses $\pi_h^k = \pi_h^{\mathrm{exp}, k}$ (Line~\ref{line:set-exp}) and \eqref{eq:W-def}, and the inequality applies \eqref{eq:one-step-U} and \eqref{eq:cond-trans}. Telescoping over $h \in [H]$ (with $\hat{V}_{k,H+1} = \check{V}_{k,H+1} = W_{k,H+1} \equiv 0$) and applying \eqref{eq:ind-opt-pess} at $h = 1$ on $k \notin \cK_{\mathrm{exp}}$ establishes \eqref{eq:unroll-normal}--\eqref{eq:unroll-exp}.
\end{proof}

\begin{proof}[Proof of Lemma~\ref{lem:within-var}]
Work on $\cE_{\mathrm{reg}, k} \in \cF_{k,1}^-$. For every $h \in [H]$, we have
\begin{align*}
  \EE\big[W_{k,h+1}(s_{h+1}^k) \bigm| \cF_{k,1}^-\big]
  &= \EE\big[[\PP_h W_{k,h+1}](s_h^k, a_h^k, b_h^k) \bigm| \cF_{k,1}^-\big] \\
  &\le \EE\big[U_{k,h}(s_h^k, a_h^k, b_h^k) \bigm| \cF_{k,1}^-\big]
   \le \EE\big[W_{k,h}(s_h^k) \bigm| \cF_{k,1}^-\big],
\end{align*}
where the equality uses \eqref{eq:cond-trans} and the two inequalities follow from \eqref{eq:ind-U-lower} and \eqref{eq:W-def}. Iterating across $1, \dots, h - 1$ gives
\begin{align}\label{eq:any-policy-tower}
  \EE\big[U_{k,h}(s_h^k, a_h^k, b_h^k) \bigm| \cF_{k,1}^-\big]
  \le W_{k,1}(s_1^k)
  \qquad \forall\, h \in [H].
\end{align}
When $k \in \cK_{\mathrm{exp}}$, we have
\begin{align*}
  \EE\bigg[\sum_{h=1}^H \sigma_{k,h}^2 \;\Big|\; \cF_{k,1}^-\bigg]
  &\le \sum_{h=1}^H \Big(H + H^2 + 4 d^2 H \EE\big[U_{k,h}(s_h^k, a_h^k, b_h^k) \bigm| \cF_{k,1}^-\big]\Big) \\
  &\le 2 H^3 + 4 d^2 H^2 W_{k,1}(s_1^k)
   \le 6 d^2 H^3 W_{k,1}(s_1^k),
\end{align*}
where the first inequality uses \eqref{eq:emp-var}--\eqref{eq:sigma-def}, the second uses $H \ge 1$ and \eqref{eq:any-policy-tower}, and the third uses $W_{k,1}(s_1^k) > d^{-2}$. When $k \notin \cK_{\mathrm{exp}}$, we have
\begin{align*}
  \EE\bigg[\sum_{h=1}^H \sigma_{k,h}^2 \;\Big|\; \cF_{k,1}^-\bigg]
  &\le H^2 + \EE\bigg[\sum_{h=1}^H \big[\VV_h V_{h+1}^{\pi^k}\big](s_h^k, a_h^k, b_h^k) \;\Big|\; \cF_{k,1}^-\bigg] + 7 d^2 H \sum_{h=1}^H \EE\big[U_{k,h}(s_h^k, a_h^k, b_h^k) \bigm| \cF_{k,1}^-\big] \\
  &\le 2 H^2 + 7 d^2 H^2 W_{k,1}(s_1^k)
   \le 9 H^2,
\end{align*}
where the first inequality sums \eqref{eq:ind-var} over $h \in [H]$ (with $\pi^k = \pi^{\mathrm{cce}, k}$), the second applies Lemma~\ref{lem:ltv} to the $\cF_{k,1}^-$-measurable policy $\pi^k$ together with \eqref{eq:any-policy-tower}, and the third uses $W_{k,1}(s_1^k) \le d^{-2}$. This proves \eqref{eq:within-var}.
\end{proof}

\begin{proof}[Proof of Lemma~\ref{lem:across-ep}]
For every $(k, h) \in [K] \times [H]$, we have
\begin{align*}
  B_{k,h}
  \le 2\min\Big\{H,\, 5\beta\norm{\bphi_h^k}_{\bSigma_{\bar{k}, h}^{-1}} + 2\varepsilon_0\Big\}
  \le 2 U_{k,h}(s_h^k, a_h^k, b_h^k), \qquad
  B_{k,h}^2
  \le 4 H U_{k,h}(s_h^k, a_h^k, b_h^k)
  \le \frac{\sigma_{k,h}^2}{d^2},
\end{align*}
where we used \eqref{eq:Bkh-Yk-def}, \eqref{eq:det-U-floor}, $U_{k,h} \in [0, H]$, and \eqref{eq:sigma-def}. Hence $0 \le Y_k \le H / d^2$ for all $k \in [K]$, and summing $Y_k$ over $k \in [K]$ gives
\begin{align}\label{eq:Y-sum-det}
  \sum_{k=1}^K Y_k
  &\le \sum_{k=1}^K \sum_{h=1}^H \frac{72\beta^2 \norm{\bphi_h^k}_{\bSigma_{\bar{k}, h}^{-1}}^2 + 18\varepsilon_0^2}{\sigma_{k,h}^2} \notag\\
  &\le 144\beta^2 \sum_{h=1}^H \sum_{k=1}^K \norm{\xb_{k,h}}_{\bSigma_{k,h}^{-1}}^2 + 18 K \varepsilon_0^2
   \le 288\beta^2 d H \iota + 1,
\end{align}
where the first inequality applies $(u + v)^2 \le 2 u^2 + 2 v^2$ to \eqref{eq:Bkh-Yk-def}, the second uses $\norm{\bphi_h^k}_{\bSigma_{\bar{k}, h}^{-1}}^2 \le 2\norm{\bphi_h^k}_{\bSigma_{k,h}^{-1}}^2$ and $\sigma_{k,h}^2 \ge H$ from Lemma~\ref{lem:leverage}, and the third uses \eqref{eq:det-leverage} and \eqref{eq:param-choices}.
Since $Y_k \in [0, H / d^2]$ is adapted to $\{\cF_{k+1, 1}^-\}_{k=0}^K$, applying Lemma~\ref{lem:mult-freedman} with $R = H / d^2$ and $\delta' = \delta / 32$ directly yields $\PP(\cE_{\mathrm{pot}}) \ge 1 - \delta / 32$. Finally, on $\cE_{\mathrm{pot}}$, for any subset $\cK' \subseteq [K]$,
\begin{align*}
  \sum_{k \in \cK'} \EE\bigg[\sum_{h=1}^H B_{k,h} \;\Big|\; \cF_{k,1}^-\bigg]
  &\le \sum_{k \in \cK'} \Big(\EE\big[Y_k \bigm| \cF_{k,1}^-\big]\Big)^{1/2} \bigg(\EE\bigg[\sum_{h=1}^H \sigma_{k,h}^2 \;\Big|\; \cF_{k,1}^-\bigg]\bigg)^{1/2} \\
  &\le \bigg(\sum_{k=1}^K \EE\big[Y_k \bigm| \cF_{k,1}^-\big]\bigg)^{1/2} \bigg(\sum_{k \in \cK'} \EE\bigg[\sum_{h=1}^H \sigma_{k,h}^2 \;\Big|\; \cF_{k,1}^-\bigg]\bigg)^{1/2} \\
  &\le O\big(d\sqrt{H \iota}\,\iota_\delta\big) \bigg(\sum_{k \in \cK'} \EE\bigg[\sum_{h=1}^H \sigma_{k,h}^2 \;\Big|\; \cF_{k,1}^-\bigg]\bigg)^{1/2},
\end{align*}
where the first two inequalities apply Cauchy--Schwarz across $h \in [H]$, under $\EE[\,\cdot \mid \cF_{k,1}^-]$, and across $k \in \cK'$, and the last substitutes \eqref{eq:E-pot-def} and \eqref{eq:Y-sum-det} with $\beta = O(\sqrt{d\iota\iota_\delta} + \iota_\delta)$ and $\iota \le 2\iota_\delta$. This establishes \eqref{eq:cond-cs}.
\end{proof}

\section{Implementation and Computational Complexity of \texorpdfstring{\algname{}}{UE-CCE-LSVI}}\label{app:find-cce}

This appendix specifies the equilibrium backup subroutine \findcce{} (Algorithm~\ref{alg:find-cce}) and its equilibrium guarantees (Appendix~\ref{app:find-cce-guarantee}), the parameter-space outward rounding scheme used in Line~\ref{line:round} of Algorithm~\ref{alg:main} (Appendix~\ref{app:find-cce-round}), and the total computational complexity of \algname{} across $K$ episodes (Appendix~\ref{app:complexity}).

\subsection{The \texorpdfstring{\findcce{}}{FIND\_CCE} Subroutine and Equilibrium Guarantees}\label{app:find-cce-guarantee}

Given an upper-confidence matrix $M_1 \in \RR^{|\cA| \times |\cB|}$ for Player~1 and a lower-confidence matrix $M_2 \in \RR^{|\cA| \times |\cB|}$ for Player~2, \citet{xie2020learning} define a \emph{coarse correlated equilibrium} (CCE) of the two-matrix general-sum game $(M_1, -M_2)$ as any joint distribution $\pi \in \Delta(\cA \times \cB)$ under which neither Player~1 (evaluated on $M_1$) nor Player~2 (evaluated on $-M_2$) can improve its expected payoff by unilaterally deviating to a fixed action. Let $\cP_{\mathrm{CCE}}(M_1, M_2) \subseteq \Delta(\cA \times \cB)$ denote the polytope of all such joint distributions, cut out by the linear constraints \eqref{eq:cce-polytope} in Algorithm~\ref{alg:find-cce}. Because $\cP_{\mathrm{CCE}}(M_1, M_2)$ can contain multiple equilibria, Algorithm~\ref{alg:find-cce} selects the unique CCE minimizing the squared Euclidean norm $\sum_{a \in \cA, b \in \cB} \pi(a, b)^2$, ensuring that $(\pi, \hat{V}, \check{V})$ is uniquely and measurably determined by $(M_1, M_2)$.

\begin{algorithm}[!ht]
\caption{$\findcce(M_1, M_2)$: Coarse Correlated Equilibrium Backup \citep{xie2020learning}}\label{alg:find-cce}
\begin{algorithmic}[1]
  \REQUIRE Upper- and lower-confidence payoff matrices $M_1, M_2 \in \RR^{|\cA| \times |\cB|}$.
  \STATE Define the coarse correlated equilibrium polytope $\cP_{\mathrm{CCE}}(M_1, M_2)$ as the set of all $\pi \in \Delta(\cA \times \cB)$ ($\pi(a, b) \ge 0$ for all $(a, b) \in \cA \times \cB$ and $\sum_{a \in \cA, b \in \cB} \pi(a, b) = 1$) satisfying the linear no-deviation constraints
  \begin{align}\label{eq:cce-polytope}
    \sum_{a \in \cA, b \in \cB} \pi(a, b) M_1(a, b) &\ge \sum_{b \in \cB} \Big(\sum_{a \in \cA} \pi(a, b)\Big) M_1(a', b) \qquad \forall\, a' \in \cA, \notag\\
    \sum_{a \in \cA, b \in \cB} \pi(a, b) M_2(a, b) &\le \sum_{a \in \cA} \Big(\sum_{b \in \cB} \pi(a, b)\Big) M_2(a, b') \qquad \forall\, b' \in \cB.
  \end{align}
  \STATE Compute the unique minimum-$\ell_2$-norm equilibrium
  \begin{align}\label{eq:qp-cce}
    \pi \leftarrow \argmin_{\pi' \in \cP_{\mathrm{CCE}}(M_1, M_2)} \sum_{a \in \cA, b \in \cB} \pi'(a, b)^2,
  \end{align}
  and set $\hat{V} \leftarrow \sum_{a \in \cA, b \in \cB} \pi(a, b) M_1(a, b)$ and $\check{V} \leftarrow \sum_{a \in \cA, b \in \cB} \pi(a, b) M_2(a, b)$.
  \RETURN $(\pi, \hat{V}, \check{V})$.
\end{algorithmic}
\end{algorithm}

\begin{lemma}[Equilibrium Guarantees of \findcce{}]\label{lem:find-cce}
For every $M_1, M_2 \in [0, H]^{|\cA| \times |\cB|}$, the polytope $\cP_{\mathrm{CCE}}(M_1, M_2)$ is non-empty, compact, and convex, and \eqref{eq:qp-cce} admits a unique minimizer $\pi^*(M_1, M_2)$ such that $(M_1, M_2) \mapsto \pi^*(M_1, M_2)$ is Borel measurable. Consequently, for every $(k, h) \in [K] \times [H]$, the policy $s \mapsto \pi_h^{\mathrm{cce}, k}(\cdot \mid s)$ and values $\hat{V}_{k,h}, \check{V}_{k,h} : \cS \to [0, H]$ computed in Line~\ref{line:cce} of Algorithm~\ref{alg:main} are measurable on $\cS$, and together with the marginals $(\mu_h^{\mathrm{cce}, k}, \nu_h^{\mathrm{cce}, k})$ satisfy, for all $s \in \cS$,
\begin{align}\label{eq:cce-guarantees}
  \max_{a' \in \cA} \sum_{b \in \cB} \nu_h^{\mathrm{cce}, k}(b \mid s)\tilde{Q}_{k,h}^+(s, a', b) \le \hat{V}_{k,h}(s), \quad
  \min_{b' \in \cB} \sum_{a \in \cA} \mu_h^{\mathrm{cce}, k}(a \mid s)\tilde{Q}_{k,h}^-(s, a, b') \ge \check{V}_{k,h}(s),
\end{align}
as well as $\hat{V}_{k,h}(s) - \check{V}_{k,h}(s) = \DD_{\pi_h^{\mathrm{cce}, k}(s)}[\tilde{Q}_{k,h}^+(s) - \tilde{Q}_{k,h}^-(s)]$.
\end{lemma}

\begin{proof}[Proof of Lemma~\ref{lem:find-cce}]
Fix $(M_1, M_2) \in [0, H]^{|\cA| \times |\cB|} \times [0, H]^{|\cA| \times |\cB|}$. By Nash's theorem \citep{nash1950equilibrium}, the finite two-player general-sum game with payoff matrices $(M_1, -M_2)$ admits at least one mixed Nash equilibrium $(\mu^{\mathrm{ne}}, \nu^{\mathrm{ne}}) \in \Delta(\cA) \times \Delta(\cB)$, whose product distribution $\mu^{\mathrm{ne}} \times \nu^{\mathrm{ne}}$ satisfies both families of linear inequalities in \eqref{eq:cce-polytope}. Hence $\cP_{\mathrm{CCE}}(M_1, M_2)$ is a non-empty, compact, convex polytope cut out by $|\cA| + |\cB| + |\cA||\cB| + 1$ linear constraints, and minimizing the $2$-strongly convex objective $\norm{\pi'}_2^2 = \sum_{a,b} \pi'(a, b)^2$ over $\cP_{\mathrm{CCE}}(M_1, M_2)$ admits a unique minimizer $\pi^*(M_1, M_2)$.

By \eqref{eq:cce-polytope}, the correspondence $(M_1, M_2) \mapsto \cP_{\mathrm{CCE}}(M_1, M_2)$ on $[0, H]^{|\cA| \times |\cB|} \times [0, H]^{|\cA| \times |\cB|}$ has a closed graph and non-empty compact values. Since $\pi' \mapsto \norm{\pi'}_2^2$ is continuous and its minimizer over $\cP_{\mathrm{CCE}}(M_1, M_2)$ is unique, $\pi^*$ is Borel measurable by \citet[Theorem~2.2]{feinberg2021mdps}.

Finally, for each $(k, h) \in [K] \times [H]$, $s \mapsto (\tilde{Q}_{k,h}^+(s, \cdot, \cdot), \tilde{Q}_{k,h}^-(s, \cdot, \cdot)) \in [0, H]^{|\cA| \times |\cB|} \times [0, H]^{|\cA| \times |\cB|}$ is measurable on $\cS$ by Assumption~\ref{ass:linear-mg}, so the policy $s \mapsto \pi_h^{\mathrm{cce}, k}(\cdot \mid s) = \pi^*(\tilde{Q}_{k,h}^+(s, \cdot, \cdot), \tilde{Q}_{k,h}^-(s, \cdot, \cdot)) \in \Delta(\cA \times \cB)$ and the value functions $\hat{V}_{k,h}(s) = \DD_{\pi_h^{\mathrm{cce}, k}(s)}[\tilde{Q}_{k,h}^+(s)]$ and $\check{V}_{k,h}(s) = \DD_{\pi_h^{\mathrm{cce}, k}(s)}[\tilde{Q}_{k,h}^-(s)] \in [0, H]$ are measurable on $\cS$. Substituting the marginals $\nu_h^{\mathrm{cce}, k}(b \mid s) = \sum_{a \in \cA} \pi_h^{\mathrm{cce}, k}(a, b \mid s)$ and $\mu_h^{\mathrm{cce}, k}(a \mid s) = \sum_{b \in \cB} \pi_h^{\mathrm{cce}, k}(a, b \mid s)$ into \eqref{eq:cce-polytope} at $(M_1, M_2) = (\tilde{Q}_{k,h}^+(s, \cdot, \cdot), \tilde{Q}_{k,h}^-(s, \cdot, \cdot))$ gives
\begin{align*}
  \hat{V}_{k,h}(s)
  &= \sum_{a \in \cA, b \in \cB} \pi_h^{\mathrm{cce}, k}(a, b \mid s)\tilde{Q}_{k,h}^+(s, a, b)
   \ge \max_{a' \in \cA} \sum_{b \in \cB} \nu_h^{\mathrm{cce}, k}(b \mid s)\tilde{Q}_{k,h}^+(s, a', b), \\
  \check{V}_{k,h}(s)
  &= \sum_{a \in \cA, b \in \cB} \pi_h^{\mathrm{cce}, k}(a, b \mid s)\tilde{Q}_{k,h}^-(s, a, b)
   \le \min_{b' \in \cB} \sum_{a \in \cA} \mu_h^{\mathrm{cce}, k}(a \mid s)\tilde{Q}_{k,h}^-(s, a, b'),
\end{align*}
which is \eqref{eq:cce-guarantees}, while linearity of $\DD_{\pi_h^{\mathrm{cce}, k}(s)}[\cdot]$ gives $\hat{V}_{k,h}(s) - \check{V}_{k,h}(s) = \DD_{\pi_h^{\mathrm{cce}, k}(s)}[\tilde{Q}_{k,h}^+(s) - \tilde{Q}_{k,h}^-(s)]$.
\end{proof}

\subsection{Parameter-Space Outward Rounding}\label{app:find-cce-round}

Adapting Appendix~D of \citet{xie2020learning}, Line~\ref{line:round} of Algorithm~\ref{alg:main} performs outward discretization directly in parameter space without materializing the function class $\cG_h$. For any scalar $u \in \RR$, bound $R > 0$, and grid step $\tau \in (0, R]$, define the $O(1)$-time nearest-grid rounding map
\begin{align}\label{eq:scalar-round}
  \cR_\tau(u; R) \coloneqq \tau \cdot \Big[\floor[\Big]{\frac{u}{\tau} + \frac{1}{2}}\Big]_{[-\ceil{R / \tau},\, \ceil{R / \tau}]},
\end{align}
which satisfies $|\cR_\tau(u; R) - u| \le \tau / 2$ whenever $|u| \le R$ and takes at most $2\ceil{R / \tau} + 1 \le 5 R / \tau$ distinct values.

At each update episode $k$ and stage $h \in [H]$, set the vector and matrix grid step sizes to
\begin{align*}
  \delta_{\mathrm{v}} \coloneqq \frac{\varepsilon_0}{2\sqrt{d}}, \qquad
  \delta_{\mathrm{m}} \coloneqq \frac{\varepsilon_0^2}{200 d \beta^2}.
\end{align*}
Line~\ref{line:round} rounds $\hat{\ub}_{k,h}, \hat{\wb}_{k,h}, \check{\wb}_{k,h} \in \RR^d$ coordinate-wise via $\cR_{\delta_{\mathrm{v}}}(\cdot; H^{3/2}\sqrt{dK})$ to obtain $\ub_{k,h}^+, \wb_{k,h}^+, \wb_{k,h}^-$, and rounds the upper-triangular entries (indices $1 \le i \le j \le d$, mirrored symmetrically) of $\bSigma_{k,h}^{-1}$ via $\cR_{\delta_{\mathrm{m}}}(\cdot; H^2)$ to obtain the symmetric matrix $\tilde{\bSigma}_{k,h}^{-1}$. Lemma~\ref{lem:rounding} shows that inserting $(\ub_{k,h}^+, \wb_{k,h}^+, \wb_{k,h}^-, \tilde{\bSigma}_{k,h}^{-1})$ into \eqref{eq:U-round-def}--\eqref{eq:Qminus-round-def} bounds the unrounded scores outward within $\varepsilon_0$.

\subsection{Computational Complexity Analysis}\label{app:complexity}

\begin{lemma}[Per-Stage Rounding and Per-State \findcce{} Cost]\label{lem:find-cce-cost}
In the real-arithmetic model (with unit-cost arithmetic, square-root, floor, and clip operations) augmented with an exact convex-QP oracle for \eqref{eq:qp-cce}, for every update episode $k$ and stage $h \in [H]$, the parameter-space rounding in Line~\ref{line:round} of Algorithm~\ref{alg:main} takes $O(d^2)$ operations. Moreover, for every queried state $s \in \cS$, forming $U_{k,h}(s, \cdot, \cdot)$, $\tilde{Q}_{k,h}^{\pm}(s, \cdot, \cdot)$, $W_{k,h}(s)$, and $\pi_h^{\mathrm{exp}, k}(s)$ in Lines~\ref{line:U-def}--\ref{line:W-def} takes $O(d^2 |\cA||\cB|)$ operations, and calling $\findcce\big(\tilde{Q}_{k,h}^+(s, \cdot, \cdot), \tilde{Q}_{k,h}^-(s, \cdot, \cdot)\big)$ in Line~\ref{line:cce} makes one oracle call to a strongly convex quadratic program over $|\cA||\cB|$ variables with $|\cA| + |\cB| + |\cA||\cB| + 1$ linear constraints (plus $O(|\cA||\cB|)$ operations to evaluate $\hat{V}_{k,h}(s)$ and $\check{V}_{k,h}(s)$).
\end{lemma}

\begin{proof}[Proof of Lemma~\ref{lem:find-cce-cost}]
The scalar map \eqref{eq:scalar-round} takes $O(1)$ operations per entry, and Line~\ref{line:round} rounds three vectors in $\RR^d$ and the $d(d + 1) / 2$ upper-triangular entries of one symmetric $d \times d$ matrix, requiring $O(d^2)$ operations. At any queried state $s \in \cS$, evaluating \eqref{eq:U-round-def}--\eqref{eq:Qminus-round-def} across $(a, b) \in \cA \times \cB$ computes three inner products and one quadratic form (plus a square root) in $\RR^d$ per joint action, taking $O(d^2 |\cA||\cB|)$ operations in total, after which maximizing $U_{k,h}(s, \cdot, \cdot)$ in \eqref{eq:W-def} takes $O(|\cA||\cB|)$ comparisons. Finally, in Algorithm~\ref{alg:find-cce}, $\cP_{\mathrm{CCE}}$ in \eqref{eq:cce-polytope} is cut out of $\RR^{|\cA||\cB|}$ by $|\cA||\cB|$ non-negativity constraints, one simplex normalization constraint, and $|\cA| + |\cB|$ no-deviation constraints; solving \eqref{eq:qp-cce} makes one call to the $|\cA||\cB|$-variable convex-QP oracle, and computing $(\hat{V}, \check{V})$ takes $O(|\cA||\cB|)$ operations.
\end{proof}

Across all $K$ episodes, summing the per-step and per-update costs via Lemmas~\ref{lem:leverage} and~\ref{lem:find-cce-cost} bounds the total number of convex-QP oracle calls and additional real-arithmetic operations by
\begin{align*}
  \#\{k \in [K] : k = \bar{k}\} \cdot (H - 1) K + H K &= O\big(d H^2 K \iota\big), \\
  O(d^2 H K) + \#\{k \in [K] : k = \bar{k}\} \cdot O\big(d^2 |\cA||\cB| H K\big) + O\big(d^2 |\cA||\cB| H K\big) &= O\big(d^3 |\cA||\cB| H^2 K \iota\big),
\end{align*}
where each rank-one update in Line~\ref{line:sigma-update} maintains $\bSigma_{k+1, h}^{-1}$ and $\det(\bSigma_{k+1, h})$ in $O(d^2)$ operations via the Sherman--Morrison formula and matrix determinant lemma, each of the $\#\{k \in [K] : k = \bar{k}\} = O(d H \iota)$ update episodes evaluates $(W_{k,h}, \hat{V}_{k,h}, \check{V}_{k,h})$ on $\{s_h^i\}_{i=1}^{k-1}$ across $h \in \{2, \dots, H\}$ and solves \eqref{eq:u-wtilde-def}--\eqref{eq:w-hat-check-def} in $O(d^2 H K)$ operations, and trajectory execution evaluates at most $H$ visited states per episode.

\section{Impossibility of Monotone Equilibrium Backups}\label{app:impossibility}

This appendix proves Proposition~\ref{prop:impossibility}, showing that no equilibrium backup satisfying the coupled best-response and confidence-unrolling conditions \eqref{eq:coupled-br}--\eqref{eq:coupled-unroll} of Section~\ref{sec:overview-barrier}, under any equilibrium selection rule, can be value-monotone or gap-monotone, and that an arbitrarily small entrywise tightening can trigger an $\Omega(H)$ jump in $\hat{V} - \check{V}$.

\begin{proposition}[Impossibility of Monotone Coupled Backups]\label{prop:impossibility}
Let $|\cA|, |\cB| \ge 2$ and $H > 0$. Consider any backup rule $(\overline{Q}, \underline{Q}) \mapsto (\pi, \hat{V}, \check{V}) \in \Delta(\cA \times \cB) \times [0, H]^2$ defined on all pairs $\overline{Q}, \underline{Q} \in [0, H]^{|\cA| \times |\cB|}$ with $\underline{Q} \le \overline{Q}$ that satisfies \eqref{eq:coupled-br} and \eqref{eq:coupled-unroll} (with marginals $(\mu, \nu)$ of $\pi$). No such rule can satisfy either of the following properties:
\begin{enumerate}[label=(\alph*),leftmargin=*]
  \item \emph{Value monotonicity:} $\underline{Q} \le \underline{Q}' \le \overline{Q}' \le \overline{Q}$ entrywise implies $\hat{V}' \le \hat{V}$ and $\check{V}' \ge \check{V}$;
  \item \emph{Gap monotonicity:} $\underline{Q} \le \underline{Q}' \le \overline{Q}' \le \overline{Q}$ entrywise implies $\hat{V}' - \check{V}' \le \hat{V} - \check{V}$.
\end{enumerate}
In fact, for every $\xi \in (0, H / 7]$, there exist nested matrices $0 \le \underline{Q} = \underline{Q}' \le \overline{Q}' \le \overline{Q} \le H$ satisfying $\max_{a,b}\big(\overline{Q}(a, b) - \overline{Q}'(a, b)\big) = 3\xi$ on which every rule satisfying \eqref{eq:coupled-br}--\eqref{eq:coupled-unroll} yields $(\hat{V}, \check{V}) = (4\xi, \xi)$ and $(\hat{V}', \check{V}') = (H - 2\xi, 0)$, simultaneously violating both inequalities in~(a) and enlarging $\hat{V} - \check{V}$ by $H - 5\xi$.
\end{proposition}

\begin{proof}[Proof of Proposition~\ref{prop:impossibility}]
Partition $\cA = \cA_1 \sqcup \cA_2$ with $\cA_1 = \{a_1\}$ and $\cA_2 = \cA \setminus \{a_1\} \ne \emptyset$, and $\cB = \cB_1 \sqcup \cB_2$ with $\cB_1 = \{b_1\}$ and $\cB_2 = \cB \setminus \{b_1\} \ne \emptyset$. Any $2 \times 2$ matrix $M = (M_{ij})_{i,j \in \{1, 2\}} \in [0, H]^{2 \times 2}$ lifts to $Q \in [0, H]^{|\cA| \times |\cB|}$ by setting $Q(a, b) \coloneqq M_{ij}$ for $(a, b) \in \cA_i \times \cB_j$, and for any $\pi \in \Delta(\cA \times \cB)$, collapsing the block probabilities $p_{ij} \coloneqq \pi(\cA_i \times \cB_j)$ preserves row and column marginals, best-response values, and matrix expectations. In particular, for any $l \in \{1, 2\}$, testing row $l$ for the maximizer and column $l$ for the minimizer in \eqref{eq:coupled-br} yields
\begin{align}\label{eq:imp-br-test}
  \hat{V} \ge \sum_{i,j=1}^2 p_{ij}\overline{M}_{lj}, \qquad
  \check{V} \le \sum_{i,j=1}^2 p_{ij}\underline{M}_{il},
\end{align}
and subtracting the two bounds in \eqref{eq:imp-br-test} against \eqref{eq:coupled-unroll} gives
\begin{align}\label{eq:imp-master}
  0 \ge (\hat{V} - \check{V}) - \sum_{i,j=1}^2 p_{ij}\big(\overline{M}_{ij} - \underline{M}_{ij}\big)
  \ge \sum_{i,j=1}^2 p_{ij}\big(\overline{M}_{lj} - \overline{M}_{ij} + \underline{M}_{ij} - \underline{M}_{il}\big).
\end{align}

Fix $\xi \in (0, H / 7]$, and lift $(\overline{M}, \underline{M})$ and $(\overline{M}', \underline{M}')$ of \eqref{eq:jump-matrices} to $(\overline{Q}, \underline{Q})$ and $(\overline{Q}', \underline{Q}')$, with block probabilities $(p_{ij})$ and $(p'_{ij})$. Evaluating \eqref{eq:imp-master} at $l = 1$ on $(\overline{M}, \underline{M})$ and at $l = 2$ on $(\overline{M}', \underline{M}')$ gives
\begin{align*}
  0 \ge \xi\big(p_{12} + p_{21} + p_{22}\big) = \xi(1 - p_{11}), \qquad
  0 \ge \xi\big(p'_{11} + p'_{12} + p'_{21}\big) = \xi(1 - p'_{22}),
\end{align*}
which forces $p_{11} = 1$ and $p'_{22} = 1$. Substituting $p_{11} = 1$ and $p'_{22} = 1$ into \eqref{eq:imp-br-test} and \eqref{eq:coupled-unroll} (with $\check{V}' \ge 0$) yields
\begin{align*}
  \hat{V} &\ge 4\xi, & \check{V} &\le \xi, & \hat{V} - \check{V} &\le 3\xi, \\
  \hat{V}' &\ge H - 2\xi, & 0 \le \check{V}' &\le 0, & \hat{V}' - \check{V}' &\le H - 2\xi,
\end{align*}
so $(\hat{V}, \check{V}) = (4\xi, \xi)$ and $(\hat{V}', \check{V}') = (H - 2\xi, 0)$. Since $0 < \xi \le H / 7$, we obtain
\begin{align*}
  \hat{V}' = H - 2\xi > 4\xi = \hat{V}, \qquad
  \check{V}' = 0 < \xi = \check{V}, \qquad
  (\hat{V}' - \check{V}') - (\hat{V} - \check{V}) = H - 5\xi > 0,
\end{align*}
establishing the quantitative claim and proving both~(a) and~(b).
\end{proof}

\section{Auxiliary Lemmas}\label{app:aux}

In this appendix, we collect standard martingale concentration, linear-algebraic, and conditional variance lemmas used throughout Appendices~\ref{section:proof_main}--\ref{app:proof-lemmas}.

\begin{lemma}[Multiplicative Freedman Inequality, \citealt{foster2023foundations}, Lemma~A.4]\label{lem:mult-freedman}
Let $\{X_t\}_{t=1}^n$ be a sequence of random variables adapted to a filtration $\{\cF_t\}_{t=0}^n$ satisfying $X_t \in [0, R]$ almost surely for some $R > 0$. Then for any $\delta' \in (0, 1)$, with probability at least $1 - \delta'$,
\begin{align*}
  \sum_{t=1}^n \EE\big[X_t \bigm| \cF_{t-1}\big] \le 2\sum_{t=1}^n X_t + 4 R \ln(2 / \delta').
\end{align*}
\end{lemma}

\begin{lemma}[Determinant-Trace, Elliptical Potential, and Determinant Ratio, \citealt{abbasi2011improved}, Lemmas~10--12]\label{lem:app-elliptical}
Let $\lambda_0 > 0$ and $\xb_1, \dots, \xb_K \in \RR^d$, and define $\Zb_k \coloneqq \lambda_0 \Ib_d + \sum_{i=1}^{k-1} \xb_i \xb_i^\top$ for $k \in [K+1]$. Then:
\begin{enumerate}[label=(\alph*),leftmargin=*]
  \item If $\norm{\xb_k}_2 \le L$ for all $k \in [K]$, then $\det(\Zb_{K+1}) / \det(\Zb_1) \le \big(1 + K L^2 / (d\lambda_0)\big)^d$.
  \item $\sum_{k=1}^K \min\big\{1, \norm{\xb_k}_{\Zb_k^{-1}}^2\big\} \le 2\ln\big(\det(\Zb_{K+1}) / \det(\Zb_1)\big)$.
  \item For any symmetric $\zero \prec \Ab \preceq \Bb$ in $\RR^{d \times d}$ and $\xb \in \RR^d$, $\norm{\xb}_{\Ab^{-1}}^2 \le \big(\det(\Bb) / \det(\Ab)\big)\norm{\xb}_{\Bb^{-1}}^2$.
\end{enumerate}
\end{lemma}

\begin{lemma}[Conditional Variance Bounds; cf.\ \citealt{chen2021implicit}, Lemma~30; \citealt{jin2018q}, proof of Lemma~C.6]\label{lem:sq-var}
For any stage $h \in [H]$, $(s, a, b) \in \cS \times \cA \times \cB$, and measurable functions $f, g : \cS \to [0, H]$ satisfying $0 \le g \le f \le H$,
\begin{gather*}
  [\VV_h f](s, a, b) \le H[\PP_h f](s, a, b), \qquad
  [\VV_h f^2](s, a, b) \le 4 H^2 [\VV_h f](s, a, b), \\
  \big|[\VV_h f](s, a, b) - [\VV_h g](s, a, b)\big| \le 2 H[\PP_h(f - g)](s, a, b).
\end{gather*}
\end{lemma}

\begin{lemma}[Law of Total Variance; cf.\ \citealt{azar2017minimax}, Lemma~8; \citealt{jin2018q}, Lemma~C.5]\label{lem:ltv}
For any Markov joint policy $\pi = \{\pi_h\}_{h=1}^H$ and initial state $s_1 \in \cS$,
\begin{align*}
  \EE_\pi\bigg[\sum_{h=1}^H \big[\VV_h V_{h+1}^\pi\big](s_h, a_h, b_h) \;\Big|\; s_1\bigg]
  \le \EE_\pi\Bigg[\bigg(\sum_{h=1}^H r_h(s_h, a_h, b_h) - V_1^\pi(s_1)\bigg)^2 \;\Bigg|\; s_1\Bigg]
  \le H^2.
\end{align*}
\end{lemma}

\begin{proof}[Proof of Lemma~\ref{lem:ltv}]
Abbreviating $r_{h'} = r_{h'}(s_{h'}, a_{h'}, b_{h'})$, for each $h \in [H]$ we expand
\begin{align*}
  &\EE_\pi\Bigg[\bigg(\sum_{h'=h}^H r_{h'} - V_h^\pi(s_h)\bigg)^2 \;\Bigg|\; s_h\Bigg] \\
  &\quad = \EE_\pi\Bigg[\bigg(\sum_{h'=h+1}^H r_{h'} - V_{h+1}^\pi(s_{h+1}) + \big(r_h + V_{h+1}^\pi(s_{h+1}) - V_h^\pi(s_h)\big)\bigg)^2 \;\Bigg|\; s_h\Bigg] \\
  &\quad = \EE_\pi\Bigg[\bigg(\sum_{h'=h+1}^H r_{h'} - V_{h+1}^\pi(s_{h+1})\bigg)^2 \;\Bigg|\; s_h\Bigg] + \EE_\pi\Big[\big(r_h + V_{h+1}^\pi(s_{h+1}) - V_h^\pi(s_h)\big)^2 \Bigm| s_h\Big] \\
  &\quad \ge \EE_\pi\Bigg[\EE_\pi\Bigg[\bigg(\sum_{h'=h+1}^H r_{h'} - V_{h+1}^\pi(s_{h+1})\bigg)^2 \;\Bigg|\; s_{h+1}\Bigg] \;\Bigg|\; s_h\Bigg] + \EE_\pi\Big[\big[\VV_h V_{h+1}^\pi\big](s_h, a_h, b_h) \Bigm| s_h\Big],
\end{align*}
where the second equality applies the tower property since $\EE_\pi\big[\sum_{h'=h+1}^H r_{h'} - V_{h+1}^\pi(s_{h+1}) \bigm| s_h, a_h,\allowbreak b_h, s_{h+1}\big] = 0$, and the inequality conditions on $(s_h, a_h, b_h)$ using
\begin{align*}
  &\EE_\pi\Big[\big(r_h + V_{h+1}^\pi(s_{h+1}) - V_h^\pi(s_h)\big)^2 \Bigm| s_h, a_h, b_h\Big] \\
  &\quad = \big[\VV_h V_{h+1}^\pi\big](s_h, a_h, b_h) + \Big(r_h + [\PP_h V_{h+1}^\pi](s_h, a_h, b_h) - V_h^\pi(s_h)\Big)^2
   \ge \big[\VV_h V_{h+1}^\pi\big](s_h, a_h, b_h).
\end{align*}
Iterating across $h = 1, \dots, H$ (with $V_{H+1}^\pi \equiv 0$) yields the first inequality of the lemma, and $\sum_{h=1}^H r_h \in [0, H]$ yields the second.
\end{proof}

\begin{lemma}[Bernstein-Type Self-Normalized Martingale Inequality, \citealt{zhou2022computationally}, Theorem~4.3; \citealt{he2023nearly}, Lemma~4.1]\label{lem:zhou-bernstein}
Let $\{\cF_i\}_{i=1}^\infty$ be a filtration, let $\xb_i \in \RR^d$ be $\cF_i$-measurable with $\norm{\xb_i}_2 \le L$, and let $\eta_i \in \RR$ be $\cF_{i+1}$-measurable satisfying $\EE[\eta_i \mid \cF_i] = 0$, $\EE[\eta_i^2 \mid \cF_i] \le \sigma_0^2$, and $|\eta_i| \le R$ almost surely ($L, \sigma_0, R > 0$). For $\lambda_0 > 0$, define $\Zb_k \coloneqq \lambda_0 \Ib_d + \sum_{i=1}^{k-1} \xb_i \xb_i^\top$. Then for any $\delta' \in (0, 1)$ and $\epsilon' \in (0, R]$, with probability at least $1 - \delta'$, simultaneously for all $k \in [K]$,
\begin{align*}
  \Big\|\sum_{i=1}^{k-1} \xb_i \eta_i\Big\|_{\Zb_k^{-1}} \le 12\sigma_0\sqrt{d\ln\Big(1 + \frac{K L^2}{d\lambda_0}\Big)\ell_K} + 24\ell_K \max_{1 \le i \le k-1}\Big\{|\eta_i|\min\big\{1, \norm{\xb_i}_{\Zb_i^{-1}}\big\}\Big\} + 6\ell_K \epsilon',
\end{align*}
where $\ell_K \coloneqq \ln\big(32(\ln(R / \epsilon') + 1)K^2 / \delta'\big)$.
\end{lemma}

\bibliographystyle{ims}
\bibliography{ref}

\end{document}